\PassOptionsToPackage{sort&compress}{natbib}
\documentclass[graybox,natbib]{SNmult}
\usepackage{type1cm,graphicx,amsmath,amssymb,booktabs,tabularx,array,tikz,url}
\usepackage[bottom]{footmisc}
\usepackage{txfonts}
\usetikzlibrary{positioning,arrows.meta}
\setcitestyle{numbers,square,comma}
\begin{document}
\title*{Embodied Visuo-Tactile Intelligence in Robotics:}
\subtitle{\large\bfseries From Predictive Perception and Active Learning to Robust Grasping and Manipulation}
\titlerunning{Embodied Visuo-Tactile Intelligence in Robotics}
\author{Mohsen Kaboli}
\authorrunning{Mohsen Kaboli}
\makeatletter
\renewcommand{\institutename}{\begingroup\small\raggedright\def\at{\par}\noindent RoboTac Lab, Eindhoven University of Technology, Eindhoven, The Netherlands; BMW Group Center of AI \& Invention, Munich, Germany, e-mail: \texttt{m.kaboli@tue.nl} \url{https://www.robotac.eu}\par\endgroup\vspace{5dd}}
\makeatother
\institute{Mohsen Kaboli \at RoboTac Lab, Eindhoven University of Technology, Eindhoven, The Netherlands; BMW Group, Munich, Germany, \email{m.kaboli@tue.nl} \url{https://www.robotac.eu}}
\maketitle

\abstract{Vision provides global information about the geometry of an object, but properties such as friction, mass distribution and compliance often become observable only through physical interaction. This distinction is central to grasping and manipulation in unstructured environments. We review tactile sensing and signal processing, visuo-tactile reconstruction and pose estimation, cross-modal learning, and the identification of physical properties through active exploration. An action-conditioned probabilistic formulation relates the measurements collected during interaction to estimates of object state and parameters. Particular attention is paid to the distinction between predicting contact dynamics and using those predictions in a manipulation policy. Recent tactile foundation models and visuo-tactile world models are considered alongside geometric and mechanics-based methods. Studies of grasp stabilization, slip regulation, in-hand manipulation, assembly and nonrigid objects are examined in terms of their experimental conditions and physical outcomes. Across these applications, the observability of contact-dependent properties, the reliability of predictions under unfamiliar actions, and the response time of tactile control remain important determinants of robust manipulation.
}
 
\section{Introduction}\label{sec:intro}
A camera can locate the visible walls of a closed container. The same image may be consistent with an empty container, a heavy one, or one whose contents can shift. Contact provides a way to distinguish some of these hypotheses: local indentation relates force to displacement, and lifting changes which forces the robot must support. The action alters both the object state and the evidence available to the estimator. This is the connection between active vision \cite{aloimonos1988active}, interactive perception \cite{bohg2017interactive}, and tactile object exploration \cite{ral-mohsen,kaboli_review_tro}.

Optical measurements depend on viewpoint, illumination and material optics; depth returns on transparent objects may describe the background. Touch samples the region reached by the robot. The signal depends on load, motion and sensor mechanics. A point measured under compression, for example, is evidence about the loaded surface and may be displaced from the unloaded surface. These failure modes matter when visual and tactile observations constrain the same geometry.

The scope of this narrative review extends from object recognition and geometric reconstruction to physical parameter estimation and prehensile and non-prehensile manipulation. The discussion builds in part on the doctoral research of Prajval Kumar Murali and Anirvan Dutta, and on earlier work on active tactile object learning \cite{kaboli2017thesis}. It includes selected publications and preprints available through December 2026. Related reviews have addressed Physical AI, contact-centric intelligence and tactile manipulation from a broader perspective \cite{kaboli2026physicaltouch,kaboli2026contactcentric,kaboli2026tactilemanip}. Here the emphasis is on how a visuo-tactile estimate is obtained during interaction and how it can be used to select and regulate a physical action. Because the studies differ substantially in their experimental protocols and objectives, their reported results are discussed in context rather than pooled quantitatively.

\noindent\textbf{Example: lifting a closed container.} Suppose the task is to lift a container without denting its walls or letting it rotate out of the grasp. A new view can narrow pose uncertainty; a supported press can test wall deformation; a lift can constrain the load. A low force at one fingertip does not establish a low total mass. Sections~\ref{sec:filter}, \ref{sec:grasp}, and \ref{sec:evaluation} use this example to connect sensing, estimation and control. It is an illustration, not a reported experiment \cite{bohg2017interactive,kaboli2016tactile,dutta2025predictive}.

\subsection{Five principles of embodied visuo-tactile intelligence}
Five principles help relate the sensing problem to the manipulation problem.
\begin{enumerate}
\item \textbf{Action-dependent sensing.} The robot's morphology, motion, load and contact history shape the available observations. Consequently, a perception model should specify the physical acquisition conditions, rather than treating tactile signals as context-free images.
\item \textbf{Cross-modal complementarity.} Vision supplies global and often noncontact information; touch supplies local, contact-dependent measurements. Their reliability changes over time. Preserve modality-specific evidence and update shared hypotheses when measurements disagree.
\item \textbf{Predictive perception.} Forecast sensory and physical outcomes under candidate actions, including uncertainty over alternative contact modes. Prediction should be evaluated on future, independently measured outcomes.
\item \textbf{Interactive uncertainty reduction and active learning.} Select probes that disambiguate the object or acquire informative training experience. Updating an instance-level belief and learning a reusable model are distinct objectives.
\item \textbf{Task-oriented adaptation.} Use the resulting estimates and predictions to improve action decisions. Retention, force, damage, completion time and recovery should accompany perception metrics when robustness of manipulation is claimed.
\end{enumerate}
These principles are interdependent. In a closed-loop system, the belief obtained from an encoder or state estimator influences the subsequent action, which in turn determines the next contact and measurement. The value of integrating these components must ultimately be established through physical experiments.

\section{From multisensory integration to predictive sensorimotor processing}
\subsection{Biological inspiration and its limits}
Human exploration combines visual expectations, cutaneous information and proprioception. Exploratory procedures such as contour following, lateral motion, pressure and unsupported holding preferentially reveal different object attributes \cite{lederman1987hand,klatzky2009haptic}. Visual and haptic cues can be combined in a manner consistent with reliability-weighted estimation under controlled conditions \cite{ernst2002,kording2004bayesian}. Such findings motivate modality-dependent likelihoods rather than a fixed fusion ratio. The presence of cross-modal responses in object-selective cortical regions also motivates representations that relate information acquired by different senses \cite{amedi2002convergence,james2010h}.

Predictive coding and sensorimotor forward models motivate the use of expectations in processing new observations \cite{rao1999,clark_2013,wolpert1998,blakemore1998central}. In robotics, a forward model makes a testable prediction about the consequences of an action, and a filter revises the state estimate after the action is executed. These are engineering uses of related ideas, not a test of a universal theory of human perception. Action selection by expected information gain alone should not be equated with the full active-inference formalism \cite{friston2010}.

\subsection{Working terminology}
\begin{figure}[!htbp]
\centering
\begin{tikzpicture}[>=Stealth,box/.style={draw,rounded corners,align=center,font=\small,minimum height=10mm,minimum width=36mm}]
\node[box] (belief) at (0,2.8) {Current belief $b_t$};
\node[box] (score) at (4.8,2.8) {Predict and score\\candidate commands};
\node[box] (act) at (4.8,1.4) {Choose $a_t$; record\\realized contact};
\node[box] (sense) at (4.8,0) {Observe $o_{t+1}$};
\node[box] (update) at (0,0) {Update to $b_{t+1}$};
\node[align=center,font=\small] (task) at (2.1,1.4) {Task cost\\and limits};
\draw[->] (belief.east)--(score.west);
\draw[->] (score.south)--(act.north);
\draw[->] (act.south)--(sense.north);
\draw[->] (sense.west)--(update.east);
\draw[->] ([xshift=-18mm]update.center) -- ++(-.4,0) |- (belief.west);
\draw[->,dashed] (task.north) -- (score.south west);
\end{tikzpicture}
\caption{Action-conditioned sensing and belief update. Task costs and constraints enter command selection, whereas pose, contact and sensing history determine the observation likelihood. Adapted conceptually from \cite{bohg2017interactive,duttashape,dutta2025predictive}.}
\label{fig:belief-cycle}
\end{figure}
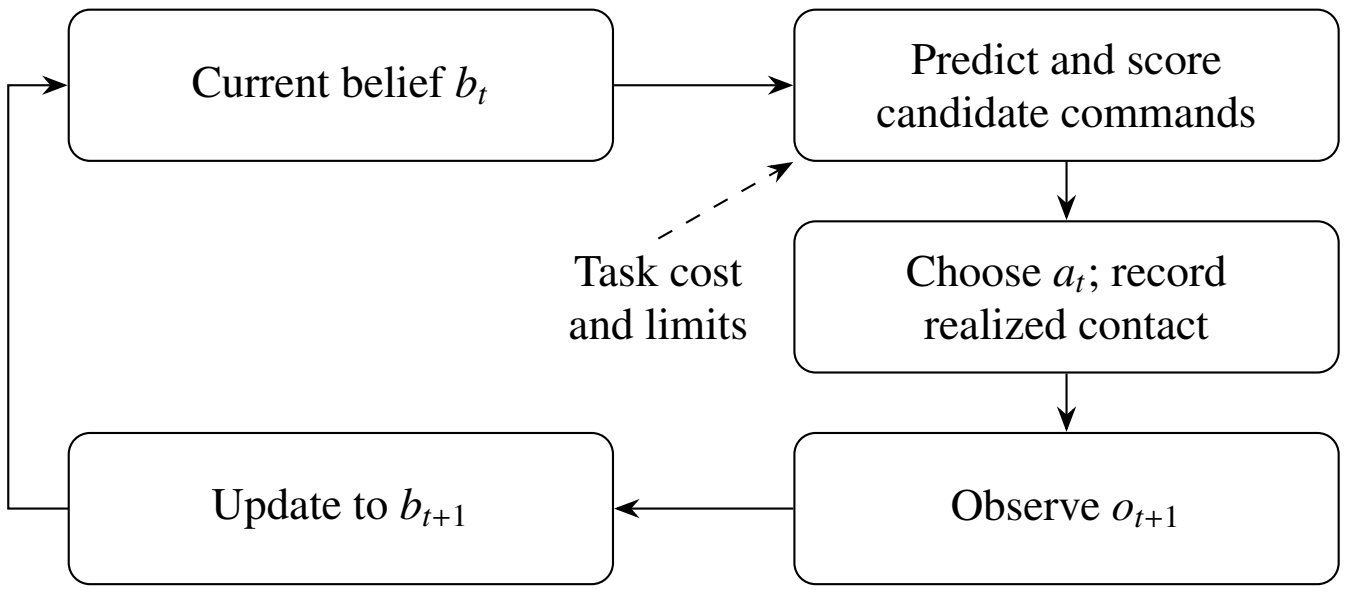

Active perception changes the sensing procedure to obtain more informative observations. This chapter uses \emph{interactive perception} for the subclass of problems in which physical interaction generates evidence, and \emph{predictive perception} for estimating an observation or state conditional on an action. Cross-modal perception uses observations from one modality to constrain inference involving another. Figure~\ref{fig:belief-cycle} outlines the resulting closed sensorimotor loop. Interactive learning updates model parameters from acquired experience. Thus an active camera can change viewpoint without learning a model, and a predictor can forecast a tactile signal without identifying the physical property that generated it \cite{aloimonos1988active,bohg2017interactive,wolpert1998}.

\section{Tactile sensing technologies for robotics}
\subsection{Physical transduction and sensor architecture}
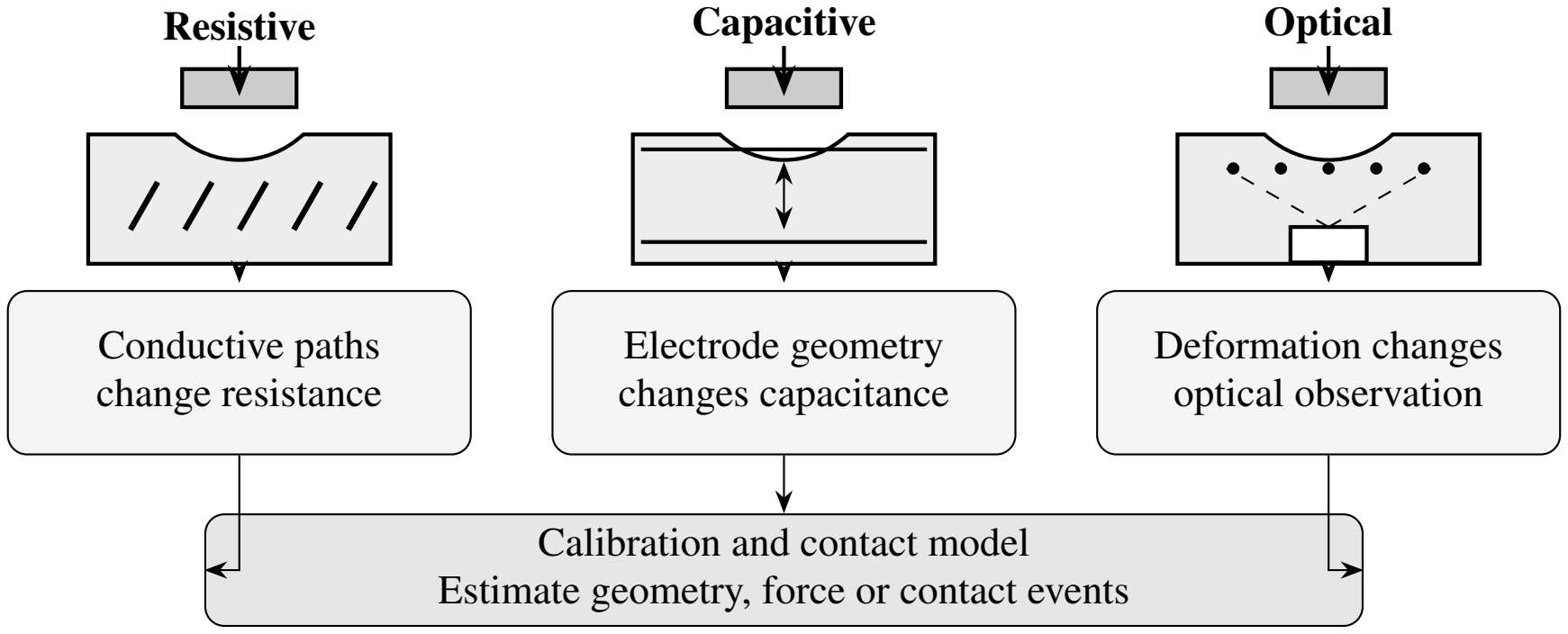
\begin{figure}[htbp]\centering
\begin{tikzpicture}[font=\small,>=Stealth,card/.style={draw,rounded corners,minimum width=34mm,minimum height=12mm,align=center,fill=black!4}]
\foreach \x/\lab in {0/Resistive,4/Capacitive,8/Optical} {
  \node[font=\small\bfseries] at (\x,2.4) {\lab};
  \draw[thick,fill=black!20] (\x-0.42,1.8) rectangle (\x+0.42,2.08);
  \draw[->,thick] (\x,2.25)--(\x,1.88);
  \draw[thick,fill=black!7] (\x-1.11,1.6) -- (\x-.47,1.6) .. controls (\x-.2,1.35) and (\x+.2,1.35) .. (\x+.47,1.6) -- (\x+1.11,1.6) -- (\x+1.11,.65)--(\x-1.11,.65)--cycle;
}
\foreach \i in {-.8,-.4,0,.4,.8}{\draw[line width=1.2pt] (\i,.9)--++(.2,.35);}
\draw[thick] (2.95,1.49)--(5.05,1.49);
\draw[thick] (2.95,.81)--(5.05,.81);
\draw[<->] (4,1.40)--(4,.90);
\foreach \i in {7.3,7.65,8,8.35,8.7}{\fill (\i,1.35) circle (.045);}
\draw[thick,fill=white] (7.72,.66) rectangle (8.28,.92);
\draw[dashed] (8,.92)--(7.25,1.35) (8,.92)--(8.75,1.35);
\node[card] (a) at (0,-.15) {Conductive paths\\change resistance};
\node[card] (b) at (4,-.15) {Electrode geometry\\changes capacitance};
\node[card] (c) at (8,-.15) {Deformation changes\\optical observation};
\foreach \x in {0,4,8}{\draw[->] (\x,.59)--(\x,.51);}
\node[draw,rounded corners,align=center,minimum width=85mm,fill=black!10] (m) at (4,-1.6) {Calibration and contact model\\Estimate geometry, force or contact events};
\draw[->] (a.south) |- (m.west); \draw[->] (b.south)--(m.north); \draw[->] (c.south) |- (m.east);
\end{tikzpicture}
\caption{Schematic comparison of three tactile transduction paths from the same idealized loaded interface. Other modalities have distinct readouts (Table~\ref{tab:sensortypes}). A calibrated measurement model is needed before inferring contact geometry or load. The diagram does not depict measured data or specific devices.}
\label{fig:sensing}
\end{figure}

A tactile sensor converts an interaction into an electrical or optical signal. The mechanical interface, transducer, sensing layout and readout each constrain what can be recovered (Fig.~\ref{fig:sensing}). A resistance change, for example, can reflect strain, contact area and temperature. Earlier reviews trace the development from discrete contact switches to flexible skin and multidirectional sensing \cite{nicholls1989survey,lee1999review,dahiya2010,dahiya2012robotic,cutkosky2016force,kappassov2015tactile,yogeswaran2015skin}. More recent reviews examine multifunctional materials, hybrid devices and integration \cite{meribout2024tactile,zhan2025tactile,liang2025multifunctional}.

\subsection{Resistive and piezoresistive sensing}
Resistive contact arrays exploit changes in conductive paths, contact resistance or bulk resistivity under deformation. For a homogeneous conductor, $R=\rho L/A$; in a composite, the effective resistivity $\rho$ itself can vary with strain through changes in conductive networks. Elastomer composites and fabrics can be fabricated over curved surfaces, making them attractive for palms, fingertips and large-area contact detection. The readout is often simpler than that required by optical imaging, although dense arrays still need multiplexing and cross-talk compensation. Flexible fabric and polymer sensors illustrate the range of possible mechanical constructions \cite{drimus2014design,buscher2015flexible,araki2012experimental}.

Resistance is rarely a unique function of applied force. Relaxation, loading history, temperature, contact geometry and aging can produce hysteresis or drift. A calibration made under a flat indenter may therefore fail for an edge contact or a distributed load. Reference channels can help compensate for a measured disturbance, but cannot distinguish mechanical states that produce the same response \cite{drimus2014design,buscher2015flexible,araki2012experimental}.

\subsection{Capacitive sensing}
For an ideal parallel-plate element, $C=\epsilon A/d$. Pressure can change electrode separation, overlap area or effective permittivity. Multielectrode arrangements can distinguish normal and tangential deformation if their sensitivity directions are sufficiently independent \cite{lee2008normal}. Large-scale integration of capacitive tactile arrays is discussed in \cite{schmitz2011methods}. Capacitive sensing can provide compact, flexible arrays, static-load sensitivity and, in certain configurations, proximity information before contact. These features suit contact acquisition and distributed grasp regulation.

Parasitic capacitances, electromagnetic coupling, moisture and cable motion complicate the readout. Shielding and guard electrodes increase integration complexity; multiplexing introduces settling time. A deformable dielectric may spread local loads over adjacent elements, making the effective spatial resolution poorer than the electrode pitch. The relationship between electrode geometry and the expected contact field should therefore be considered before selecting a learning architecture.

\subsection{Piezoelectric, triboelectric and acoustic sensing}
Piezoelectric materials generate charge in response to mechanical stress. Under a simplified uniaxial model, $Q=d_pF$, where $d_p$ is an effective charge coefficient. Practical readout circuits have finite leakage and therefore limited low-frequency response. Piezoelectric polymer films are well suited to vibration, impact and transient slip cues \cite{seminara2011electromechanical}. A static grip is better monitored with a complementary sustained-load channel. Triboelectric devices exploit charge transfer and electrostatic induction during contact and separation; flexible implementations have been investigated for electronic skin \cite{cheng2019highly}. They can generate sensing signals without externally exciting the transducer, but signal conditioning and communication still consume energy. Humidity, wear, surface chemistry and contact history complicate quantitative calibration. Acoustic sensing measures vibrations or actively transmitted waves; ultrasonic approaches offer another route to contact localization \cite{ando1995ultrasonic}. Mechanical resonances, motor noise and mounting conditions can dominate the measured spectrum. These dynamic technologies are complementary to pressure arrays, rather than substitutes for all their functions.

\subsection{Magnetic and inductive sensing}
A deformable layer containing magnetic material or a movable magnet can be monitored by Hall-effect or other magnetic field sensors. Changes in the field encode displacement and, after calibration, components of the contact force. Distributed three-axis elements such as uSkin illustrate compact multidirectional sensing on robot hands \cite{tomo2017covering}. The absence of an internal camera can simplify packaging, although magnetic elements still require mechanical support and electronics. Nonlinear field geometry, interference from actuators and neighboring magnets, temperature changes and elastomer aging affect the inverse mapping. Inductive approaches instead observe changes in inductance or coupling produced by movement of a conductive or magnetic target. They can provide robust displacement readout in suitable mechanical arrangements but require excitation circuits and careful management of nearby conductive structures. Neither magnetic nor inductive sensing directly guarantees accurate shear force estimation; the mechanical model must separate directional inputs.

\subsection{Optical tactile sensors and fiber-optic sensing}
Optical tactile imagers observe a compliant contact interface, using marker displacement, photometric cues, internal illumination or combinations of these. GelSight-based localization and shear estimation demonstrate the value of dense local geometry \cite{li2014localization,yuan2015measurement}; optical skin and compliant bubble sensors extend the available interface designs \cite{yamaguchi2017optical,alspach2019soft,kuppuswamy2019fast}. Optical sensing is particularly useful for registration of surface patches, precision alignment and detection of relative contact motion. Spatial inference can exceed nominal sampling pitch under suitable models and controlled motion \cite{lepora2015superresolution}.

Pixel spacing describes sampling in the imager; mechanical resolution depends on the deformation field and its measurement. Elastomer thickness, friction, optical distortion and illumination affect the recovery of local geometry. Force reconstruction additionally requires calibration relating the deformation to the applied load \cite{li2014localization,yuan2015measurement}. Packaging and image transport must be weighed against the area to be instrumented and the frequency of membrane replacement. Fiber-optic sensing instead encodes strain or displacement through changes in intensity, phase or wavelength; it need not form an image.

\subsection{Electrical impedance tomography, thermal and multimodal skins}
Electrical impedance tomography (EIT) reconstructs changes in conductivity from boundary electrode measurements. Its attraction for robotic skin is the possibility of spatial sensing without a separate wire for every interior sensing element \cite{kato2007tactile,silvera2014electrical}. The inverse problem is ill-conditioned, and sensitivity is spatially nonuniform; regularization and electrode calibration affect reconstructed contact location. It is often better suited to coarse distributed contact than detailed surface metrology. Thermal channels measure temperature or heat exchange, offering complementary clues about material properties. Thermal effusivity, initial temperature, dwell time and contact resistance jointly determine the transient, so a temperature reading alone cannot identify material. Multimodal skins combine force, acceleration, temperature or proximity channels to improve the range of observable properties \cite{kaboli2015humanoids,kaboli2018robust,liu2022neuro}. Their limitations include channel synchronization, calibration effort, power and data throughput.

\subsection{Force/torque sensing, event-driven readout and distributed integration}
Strain-gauge force/torque transducers and joint torque sensing provide resultant loads. They complement local tactile measurements during lifting, pushing and insertion, but a net wrench cannot in general determine an arbitrary distribution of contact forces. Event-based sensing is a readout strategy rather than a single transduction principle. It communicates changes or threshold crossings and can reduce redundant samples during quiescent periods \cite{kumagai2019event}. Neuromorphic tactile hardware and neural architectures offer approaches to encoding contact signals and efficient robotics computation \cite{sandamirskaya2022neuro}. Event-based encoding is distinct from the physical transducer and must be evaluated using acquisition-to-action latency and the accuracy of the encoded mechanical quantity. A nanowire-based sensing element provides another example of encoding contact signals \cite{taube2017nanowire}. Threshold choice affects missed small signals, timing and noise; sustained loads may require a separate state representation or periodic refresh. At the system level, modularity, wiring, mechanical fit, repairability and communication delay determine whether a sensor can be deployed across a hand or body. Distributed contact measurements also need spatial registration to the articulated robot, especially when contacts move between links.

\begin{table}[htbp]\centering\small
\caption{Qualitative comparison of major tactile transduction families. Entries describe typical engineering trade-offs, not universal specifications or experimentally measured rankings.}\label{tab:sensortypes}
\begin{tabularx}{\textwidth}{>{\raggedright\arraybackslash}p{.20\textwidth}*{3}{>{\raggedright\arraybackslash}X}}\toprule
Family & Main evidence & Advantages & Limitations \\\midrule
Resistive & Pressure, strain & Flexible, simple readout, broad coverage & Hysteresis, drift, cross-talk \\
Capacitive & Static load, deformation & Thin arrays, sensitivity, proximity in some designs & Parasitics, EMI, shielding \\
Piezoelectric & Dynamic load, vibration & Fast transient response & Charge leakage, weak DC response \\
Triboelectric & Contact transitions, motion & Signal generation through contact & Humidity, wear, history dependence \\
Magnetic or inductive & Local multidirectional displacement & Compact directional readout & Field interference, nonlinear calibration \\
Optical imaging & Local geometry and deformation & Dense spatial information & Packaging, latency, membrane wear \\
Fiber optic & Strain, bending & Remote interrogation, electrical isolation & Routing, interrogation cost \\
Acoustic & Vibration, wave propagation & Dynamic event sensing & Resonances, background noise \\
EIT & Distributed conductivity change & Reduced interior wiring & Ill-conditioned inversion \\
Thermal & Heat exchange & Complementary material cues & Slow transients, confounding \\
Force/torque & Resultant wrench & Calibrated load monitoring & No unique local contact map \\
Hybrid skin & Multiple complementary quantities & Wider observability & Integration and synchronization \\\bottomrule\end{tabularx}\end{table}

\subsection{Comparison criteria and technology selection}
Calibration requirements depend on the task. In slip correction, the relevant delay extends from physical slip onset to corrective force or motion and includes acquisition, communication, filtering and actuation. In pose estimation, contact localization uncertainty in the robot frame is more informative than nominal pixel pitch. Fragile grasping requires characterization of normal and shear ranges as well as the consequences of missed or delayed cues. Distributed sensing also requires coverage, serviceability and drift measurements after mounting. Comparing nominal specifications under different probe geometries does not establish which device is better for an installed task.

\subsection{Measured performance of representative tactile devices}
Numerical comparisons require a distinction between the sampling lattice, localization error, minimum resolvable separation and uncertainty of a force estimate. For example, a camera with hundreds of thousands of pixels does not necessarily resolve an equivalent number of independent contact forces. Mechanical deformation couples neighboring pixels. Conversely, a sparse array can localize a single force between electrodes using a calibrated spatial response. This advantage does not necessarily extend to simultaneous contacts, whose response fields may overlap.

\begin{table}[htbp]\centering\small\caption{Selected author-reported hardware measurements. Metrics are not harmonized; they describe particular prototypes and measurement protocols, not entire technology classes.}\begin{tabularx}{\textwidth}{p{.23\textwidth}XX}\toprule
Device & Reported measurement & Interpretation and limitation \\\midrule
Flexible array \cite{hu2025arraynew} & 455 sensing elements/cm$^2$; 5.33 frames/ms reported acquisition-system transmission & Check the transmitted frame definition and array configuration. The value is not camera frame rate or closed-loop bandwidth. \\
Origami capacitive skin \cite{xu2026origaminew} & 60,000 mm$^2$ coverage; single-contact mean errors below 3.5 mm and 0.04 N & Learned localization depends on load configuration; multi-contact evidence is restricted to separated loads. \\
\bottomrule\end{tabularx}\end{table}

The origami skin uses deformation transmitted across its structure to estimate contact. The origami sensor study \cite{xu2026origaminew} reports approximately 10 ms response and 20 ms recovery under a 1 N test, with acquisition at 100 Hz. Their calibration experiments distinguish a curved from a planar configuration, and evaluate repeated loading over 10,000 cycles. These observations motivate separate tests of mounting geometry, repeated use and contact multiplicity. For proximity sensing the conductive target assumption restricts applicability. The same skin should therefore not be treated as a general optical replacement for object recognition.

At system level, the data rate of an uncompressed imager is $R=WHfb$, where $W,H$ are dimensions, $f$ is the acquisition frequency and $b$ the bits per pixel. For a hypothetical imager with a $320\times240$ pixel array at 50 frames/s, an 8-bit grayscale stream requires approximately 30.7 Mbit/s and a 24-bit RGB stream requires approximately 92.2 Mbit/s, excluding protocol overhead. These are calculated examples, not measured communication rates. Compression, region-of-interest selection and on-device feature extraction can substantially alter traffic but introduce processing delay. A distributed hand with multiple devices must budget transport and synchronization alongside the sensor's mechanical bandwidth.

\subsection{Calibration and comparative experimental protocol}
For normal force, a calibrated load cell and a repeatable indenter permit measurement of the loading and unloading curves at several speeds. The maximum difference between the two curves, normalized by full-scale output, provides a hysteresis measure. Report the actual force interval and indenter geometry; a force calibration cannot be converted into a pressure calibration without specifying the area and distribution of contact. For tangential force, calibration should vary the normal preload and direction independently. Cross-axis sensitivity can then be expressed as off-diagonal terms of the local response Jacobian. A scalar sensitivity value is insufficient for a multiaxial sensor.

A spatial experiment should separately estimate repeatability at a fixed point, localization error on held-out positions and discrimination between two neighboring simultaneous loads. Dynamic tests should include step response and frequency response under representative contact stiffness. Long-term testing should record drift after remounting and changes in the compliant surface. Report the temperature interval, humidity where relevant, and the number of cycles. These criteria support meaningful comparisons between optical, electrical and magnetic devices even when a shared benchmark is unavailable.

\section{Tactile signal processing, representation and modeling}
\subsection{Acquisition, calibration and preprocessing}
Let $y_i(t)=g_i(f(t),q(t),T(t),h_t)+\epsilon_i(t)$ be the signal from element $i$, with contact field $f$, sensor configuration $q$, temperature $T$ and loading history $h_t$. Calibration estimates the response and its uncertainty. Baseline subtraction, gain correction, bad-channel masking and registration determine which distinctions the estimator retains. Independent normalization of contact frames can remove absolute load. A masked taxel should be marked unavailable rather than encoded as a measured zero \cite{goger2009tactile,schmitz2011methods}.

Sampling rates must respect the useful bandwidth of the sensor and the target phenomenon. Anti-alias filtering precedes decimation. A causal filter introduces delay, whereas an offline zero-phase filter uses future observations and is unsuitable for a real-time reflex. A moving average is computationally inexpensive but blurs transitions; a median filter rejects isolated spikes but may distort short contact events. Butterworth filters provide a smooth passband, while finite impulse response designs permit explicit phase control at the expense of delay and computation. Adaptive filtering can suppress repeatable actuator noise using a reference signal, but may remove genuine contact information correlated with motion. Filter selection requires a held-out test of the actual inference and control task.

\subsection{Time-domain, spatial and spectral descriptors}
Classical tactile representations exploit known structure. For a pressure array with nonnegative calibrated values $p_i$ and element locations $r_i$, total load is approximated by $\sum_i A_i p_i$ and its center by $\sum_i A_i p_i r_i/\sum_i A_i p_i$, where $A_i$ is element area. The centroid is defined only for positive total load; on a curved array the scalar sum is not generally the magnitude of the net force vector. Spatial moments describe contact extent and orientation; temporal derivatives reveal transitions; statistical features include variance, skewness, entropy and correlation. Feature extraction and dimension reduction have been examined in interactive recognition \cite{hoelscher2015evaluation,schopfer2009using}. Robust tactile descriptors and in-hand texture recognition were developed using multimodal robotic skin \cite{kaboli2015hand,kaboli2018robust,icra-mohsen}. Such representations can be inexpensive, interpretable and effective with relatively little labeled data. They may discard local spatial detail or depend strongly on the exploratory procedure.

For sliding contact, frequency-domain features reveal vibration energy and spectral structure. With approximately constant speed $v$ over a periodic surface with wavelength $\lambda$, a characteristic excitation frequency is $v/\lambda$. Thus velocity variation can masquerade as texture variation. Fourier spectra provide a global summary but discard timing; short-time Fourier transforms recover time-localized spectra with a window-dependent resolution trade-off. Wavelet transforms provide multiscale localization of transients, useful for intermittent slip or impacts, but involve basis and scale choices. Texture perception literature considers spatial and dynamic cues as complementary \cite{hollins2000evidence,jamali2009texture,edwards2008extracting,pestell2022artificial}. Measuring speed and normal force alongside vibration is often preferable to attempting to learn invariance to them blindly.

\subsection{Mechanics-based inversion and statistical modeling}
Mechanical models map contact load to displacement, strain or pressure. In a locally linear discretization, $y=Hf+\epsilon$, where $H$ is a calibrated sensitivity operator and $R$ below is a symmetric positive-definite noise covariance. The regularization weight satisfies $\lambda\geq0$. An estimate can be obtained by minimizing $\|R^{-1/2}(y-Hf)\|^2+\lambda\|Lf\|^2$ subject to physically admissible forces. Regularization controls noise amplification but biases the recovered field. Finite-element models can describe nonlinear elastomer deformation more accurately, at increased computational and calibration expense. Model reduction, precomputed solutions and learned surrogates trade accuracy for speed. A direct regression mapping is attractive when extensive calibration data exist, but extrapolation to unknown contact geometries or damaged sensors is uncertain. Model-based optical contact patch estimation illustrates the link between mechanical deformation and pose inference \cite{kuppuswamy2019fast}.

Probabilistic models distinguish measurement uncertainty from variation in object properties. Gaussian processes provide flexible regression and uncertainty under a chosen kernel; their exact computational cost grows cubically in the number of training samples. Recursive estimators combine measurements across time. Kalman filtering is optimal under linear Gaussian assumptions; extended and unscented variants approximate nonlinear models, and particle filters can represent multiple hypotheses at greater computational cost \cite{kalman1960new}. Contact transitions, occlusion and changing friction can violate Gaussian assumptions. A filter that reports a narrow covariance despite model mismatch can be worse for planning than a conservative estimate. Action-conditioned latent filtering extends these ideas to surface perception \cite{dutta2025tacser}.

\subsection{Classical machine learning and deep tactile models}
The choice of data structure is itself a modeling decision, separate from the classifier or neural architecture. A survey of tactile data representation identifies six commonly used structural forms and discusses the connection between hardware, encoded physical information and downstream computation \cite{albini2025representation}. For example, rearranging irregular sensor positions into a dense grid may simplify convolution but lose geometric relationships or create interpolated values that were never measured. When inference depends on physical calibration, sensor positions and missing observations must be retained.

Nearest-neighbor methods, support vector machines, trees and ensembles provide baselines on engineered features. Principal-component analysis retains directions of high variance, which need not encode the task variable. Sparse coding can support texture recognition when the learned dictionary captures discriminating structure \cite{shao2023haptic}. Comparisons with learned encoders require common data partitions, calibration procedures and comparable classifier capacity.

Convolutional networks learn local spatial or temporal patterns; they suit regular taxel grids and tactile images but require care with nonuniform sensor geometry. Recurrent networks, temporal convolutions and attention models learn sequences of contacts and can distinguish transient events from sustained interactions. Deep vibrotactile modeling has considered texture identification, slip detection and speed jointly \cite{massalim2020deep}. Set and point cloud networks preserve irregular spatial samples, as illustrated in visuo-tactile recognition \cite{parsons2022visuo}. Graph-based representations offer a means to encode neighboring taxels and articulated links. Their benefits depend on whether graph edges reflect physical coupling or merely spatial adjacency.

Self-supervised learning derives objectives from unlabeled data, including reconstruction, masked prediction, contrastive association and temporal prediction. Large-scale self-supervised pretraining has been investigated for vision-based tactile sensing \cite{higuera2024sparsh}. These approaches can reduce the need for labeled data but do not guarantee retention of force, friction or calibration information. A representation trained to match two contacts on the same object might suppress differences in applied load. Cross-modal generative models can predict plausible tactile evidence from vision \cite{xi2024cm}; plausible generation must be distinguished from recovering an unobserved physical property. An uncertain visual prior should remain uncertain until a suitable contact supplies evidence.

\begin{table}[htbp]\centering\small
\caption{Comparison of tactile processing and modeling approaches. Method families are complementary; a single system may use several.}
\begin{tabularx}{\textwidth}{>{\raggedright\arraybackslash}p{.24\textwidth}*{3}{>{\raggedright\arraybackslash}X}}\toprule
Approach & Advantages & Limitations & Suitable use \\\midrule
Calibration and filtering & Low cost, explicit corrections & Bias, delay, model dependence & Reliable raw signals \\
Spatial/statistical features & Interpretable, data efficient & Loss of fine structure & Contact and texture descriptors \\
Fourier/STFT/wavelets & Dynamic and spectral cues & Speed confounding, window choice & Texture, vibration, slip \\
Mechanics-based inversion & Physical units and constraints & Calibration, ill-conditioning & Force and contact maps \\
Gaussian processes and filters & Explicit uncertainty, temporal fusion & Scaling, model mismatch & Property and pose tracking \\
Classical classifiers & Small-data baselines & Feature dependence & Recognition \\
CNNs/point/graph models & Learned spatial structure & Domain shift, data cost & Geometry and contact patterns \\
Temporal networks/attention & Interaction history & Latency, training coverage & Slip and dynamic perception \\
Self-supervised/generative & Unlabeled learning, transfer & Physical ambiguity, uncertainty & Cross-modal prediction \\\bottomrule\end{tabularx}\end{table}

\subsection{Validation and implementation considerations}
Repeated measurements of the same object or episode should remain within a single data partition to avoid leakage. Separating sensor replacement from object replacement in the test protocol helps identify the origin of a performance loss. Force errors should be expressed in physical units and event detection errors at specified thresholds. In closed-loop experiments, both the delay from mechanical contact to correction and the resulting task outcome are relevant.

\subsection{Quantitative evidence for tactile processing and learning}
The numerical evidence for signal processing is heterogeneous because descriptors, inverse models and learned representations address different prediction targets. Table~\ref{tab:processing_evidence} separates recognition, force estimation and representation benchmarks. Comparing their percentages as if they were measurements of a single quantity would obscure their distinct experimental objectives.
\begin{table}[htbp]\centering\small\caption{Selected primary-source quantitative evidence for tactile processing. Values are author-reported, not results from a common benchmark.}\label{tab:processing_evidence}\begin{tabularx}{\textwidth}{p{.24\textwidth}XX}\toprule
Study & Reported result or experimental scale & Scope of the evidence \\\midrule
Texture descriptors \cite{kaboli2018robust} & 100\% recognition of 120 materials; 98\% for 30 in-hand objects; 90\% for 120 large objects & Four sensing technologies and two robotic platforms; different recognition tasks, not a pooled accuracy. \\
Optical tactile pretraining \cite{higuera2024sparsh} & More than 460,000 pretraining images. Examples: three-axis force regression (RMSE) and slip classification (F1). & Optical tactile representation learning. Slip labels use a friction-cone rule; F1 is not an end-to-end slip prevention measure. \\
Xu et al. \cite{xu2026origaminew} & Curved skin force errors: CNN 0.035 N, residual MLP 0.037 N, MLP 0.034 N & Comparable in-study errors; no evidence here of a universal advantage of any architecture. \\
\bottomrule\end{tabularx}\end{table}

The descriptor experiments demonstrate the value of designing features around the physics of exploration rather than the topology of one sensor. The visual appearance of a sensing membrane, for example, has no direct analogue in an accelerometer. Frequency statistics and robust temporal summaries can nevertheless encode comparable aspects of surface-induced vibrations. Their limitation is that predefined statistics may discard phase and spatial relationships relevant to slip or contact localization. Learned models can preserve different structures but should be evaluated on held-out objects, sensor replacements and acquisition sessions. The recognition results in \cite{kaboli2018robust} cannot be taken as evidence that the same features directly estimate friction coefficients or predict grasp forces.

Under the curved-skin protocol, the three neural estimators return similar force errors. When the measured response is smooth and low-dimensional, a compact regression model may suffice. A computational comparison should record memory, operations, inference latency and energy under the same processor and batch size. Without these measurements, accuracy alone cannot establish suitability for a robotic reflex.

\subsection{From signal estimates to task decisions}
For a processing pipeline with a force estimate $\hat f$ and reference $f$, report mean absolute error, root mean square error and the distribution of signed residuals. For contact events, report precision and recall at a specified detection threshold together with event-to-decision latency. In an imbalanced slip dataset, overall accuracy may reward a classifier that predicts sticking almost continuously. Use a held-out trajectory split to prevent adjacent samples from the same event appearing in training and testing. For probabilistic regression, compare empirical coverage of prediction intervals with nominal coverage. Calibration is particularly important when inferred forces determine whether a delicate object may be lifted.

Processing also introduces delay. A causal moving average of $N$ samples acquired at frequency $f_s$ has group delay $(N-1)/(2f_s)$ in its passband. At 1 kHz, a 21-sample filter therefore adds 10 ms before other delays. This analytical illustration is not a measured robot performance result. For rapid slip detection a shorter filter or a separate transient channel may be justified, whereas slower surface reconstruction can tolerate more averaging. Zero-phase offline filtering should not be used to claim real-time detection performance because it uses future observations. A practical evaluation should measure the complete sensing-to-actuation chain under realistic contact disturbances.

\section{Tactile perception and multisensory integration}
RGB cameras, stereo and active depth sensors capture different aspects of scene geometry. Depth missingness and systematic errors cannot always be approximated as additive independent Gaussian noise. Transparent and reflective objects are especially challenging because optical measurements may correspond to background surfaces rather than the target. Tactile arrays, force sensors, vibration sensors and optical tactile imagers measure distinct consequences of contact \cite{dahiya2010,kaboli_review_tro}. Optical tactile sensors image deformation of a compliant interface; their images are not ordinary images of the external scene. Sensor-specific mappings are needed to infer contact geometry, force or slip. A six-axis force sensor provides resultant wrench measurements but does not directly recover a distributed pressure field.

Reliable fusion requires temporal synchronization, kinematic calibration and a representation of uncertainty in extrinsic transformations. If a fingertip point $p_f$ is mapped to a world coordinate by $p_w=T_{wf}p_f$ in homogeneous coordinates, uncertainty in both fingertip measurement and transformation propagates into the world estimate. Linearized covariance propagation yields $\Sigma_w\approx J_p\Sigma_fJ_p^\top+J_T\Sigma_TJ_T^\top$ when errors are independent. Shared kinematic errors invalidate independence assumptions. Contact-induced motion introduces an additional state variable; accumulating tactile points in a static frame can create a distorted surface model even if every individual contact is localized accurately.

Changing a sensor's compliance changes the physical contact, not just the value assigned to a measurement. It can redistribute load, spread local deformation and change which vibration components reach the transducer. Action-conditioned latent filtering provides one example of treating the sensor's excitation and resulting signal together \cite{dutta2025tacser}. A rigidity or compliance comparison should therefore hold the probing geometry, load regime and estimation target explicit.

\section{Action-conditioned inference}\label{sec:filter}
Let $x_t=(T_t,S_t,q_t,\theta_t,c_t,\xi_t)$ denote object pose, geometry, articulation, physical parameters, identity, and other variables needed for a Markov description. Let $a_t$ be the command chosen at time $t$ and $u_t$ the realized probe trajectory or actuation input over $[t,t+1]$. A contact controller can stop or redirect the probe, so commanded depth and realized displacement are different. Record the realized input, where observable, and treat force measurements used as evidence as part of the observation rather than silently using them twice. Write $o_t=(o_t^v,o_t^\tau)$ and $h_t=(o_{1:t},u_{0:t-1})$. For a sensing protocol that externally sets the realized input, the controlled model is
\begin{equation}\label{eq:control-factor}
p(x_{0:H},o_{1:H}\mid \operatorname{do}(u_{0:H-1}))
=p(x_0)\prod_{t=1}^H p(x_t\mid x_{t-1},u_{t-1})p(o_t\mid x_t,u_{t-1}).
\end{equation}
This equation is an idealization, not a model of every contact controller. If the realized input is set by a feedback response that uses an unlogged measurement, conditioning on that input can carry information about the object. A consistent treatment therefore requires either a joint model of the controller and measurements or a protocol in which the relevant input is controlled and recorded. For an observation-based policy choosing inputs from recorded history, the known policy factors do not change the posterior conditional on that history. With a recorded input satisfying this assumption, $b_t(x)=p(x_t=x\mid h_t)$ and the Bayesian update is
\begin{align}
\bar b_{t+1}(x')&=\int p(x'\mid x,u_t)b_t(x)\,dx,\\
b_{t+1}(x')&=\frac{p(o_{t+1}\mid x',u_t)\bar b_{t+1}(x')}
{\int p(o_{t+1}\mid z,u_t)\bar b_{t+1}(z)\,dz}.
\end{align}
Integrals become sums over discrete variables. A product of modality likelihoods additionally requires conditional independence of the modalities given the modeled state, realized input and any relevant recorded history. Common calibration and unresolved contact deformation can violate that assumption. In the container example, a short commanded inward motion may produce little actual indentation because the regulator stops at a force limit. That trajectory is informative only when the attained load and displacement, and the way they were obtained, are taken into account. This formulation follows the principles of controlled filtering and interactive perception \cite{kalman1960new,bohg2017interactive,dutta2025predictive}.

\subsection{Explicit and latent state spaces}
Geometric registration and low-dimensional shape models are amenable to explicit states. Kalman filtering \cite{kalman1960new} yields the exact Gaussian posterior for linear transition and observation models with Gaussian initial state and additive Gaussian noise under the standard independence assumptions; extended and unscented filters approximate nonlinear problems. Sampling-based filters can represent multimodal pose hypotheses at increased computational cost. For poorly characterized deformable objects, a learned latent dynamical model may represent observations more efficiently than hand-designed physical states \cite{krishnan2017structured,fraccaro2016sequential,karl2017deep}. With inference network $q_\phi$ and generative model $p_\psi$, a variational objective is
\begin{equation}
\mathcal L=\mathbb E_{q_\phi(z_{1:H}\mid o,u)}[\log p_\psi(o_{1:H}\mid z,u)]-D_{\mathrm{KL}}(q_\phi(z_{1:H}\mid o,u)\Vert p_\psi(z_{1:H}\mid u)).
\end{equation}
A successful reconstruction loss establishes neither physical identifiability nor causality. Distinct latent coordinates may be equivalent under invertible transformations. Physical interventions, structural restrictions, independent measurements and out-of-distribution evaluation are needed to support claims about disentanglement or causal interpretation.

\subsection{Action selection and observability}
Let $\vartheta$ denote a persistent target parameter, such as mass during a short lift without loss of contents. For an externally set probe input $u$, expected information gain is the conditional mutual information
\begin{equation}\label{eq:information}
\mathcal I(u)=\mathbb E_{o\sim p(o\mid h_t,\operatorname{do}(u))}
 \left[D_{\mathrm{KL}}\{p(\vartheta\mid o,h_t,\operatorname{do}(u))
 \,\Vert\,p(\vartheta\mid h_t)\}\right].
\end{equation}
The predictive distribution averages over current state uncertainty, transitions, and possible observations:
\begin{equation}
p(o\mid h_t,\operatorname{do}(u))=\iint p(o\mid x',u)p(x'\mid x,u)b_t(x)\,dx'\,dx .
\end{equation}
If planning compares commands $a$ rather than prescribed realized inputs, use a closed-loop model conditioned on the command and marginalize the resulting motion and contact outcomes. A plausible next observation alone does not establish that the action would disambiguate the parameter. For example, looking at another side of the container can help resolve pose but may provide no new evidence about mass. Identify the property that matters for the decision and compare the expected information gain with time, effort and contact risk. An empirical comparison in \cite{murali2022infogain} reports comparable sparse-contact pose accuracy for several information criteria under its translation-invariant quaternion-filter protocol. This suggests that the cost and feasibility of a candidate contact may be as consequential as which information criterion is selected. Published methods use information gain to choose visual and tactile actions, but they do not guarantee observability \cite{duttashape,dutta2025predictive}.

For a decision-relevant target parameter $\vartheta$, an illustrative command-selection objective is
\begin{equation}
a_t^*\in\arg\max_{a\in\mathcal A_t}
\{\mathcal I_a-\lambda_T C_T(a)-\lambda_E C_E(a)-\lambda_R C_R(a)\}.
\label{eq:taskig}
\end{equation}
Here $\mathcal I_a=I(\vartheta;u_t,o_{t+1}\mid h_t,\operatorname{do}(a_t=a))$ is the information afforded by the recorded realized input and ensuing observation when executing the command with the actual controller. The expected time, energy and interaction-risk costs are $C_T,C_E,C_R$, with weights that put the terms on comparable utility scales; $\mathcal A_t$ denotes feasible commands. Hard load or workspace limits should be enforced separately rather than traded against information. The objective distinguishes sensing and exploitation: information about a hidden feature is useful only if it can affect the decision or a subsequent learning objective.

\paragraph{Identifiability and excitation.} Structural identifiability asks whether distinct parameter settings can produce the same observations under the permitted action family, even with unlimited ideal data. Practical identifiability asks whether finite, noisy measurements distinguish the settings with usable precision. For a locally linear observation model with mean $g(\vartheta,u)$ and positive-definite noise covariance $\Sigma$, local sensitivity is $J_u=\partial g/\partial \vartheta$. The contribution $J_u^\top\Sigma^{-1}J_u$ to the information matrix is singular if some parameter directions do not affect that observation. Combining probes with different sensitivity directions can reduce rank deficiency. This local criterion is not a proof of global identifiability and is insufficient for contact transitions that invalidate the linearization. In the container example, measuring an unknown combination of tangential load and normal force at one contact cannot generally identify mass and friction separately. A static unsupported lift and a separate controlled sliding test constrain different quantities.

\section{Geometric perception, reconstruction and registration}
\subsection{Representations and their trade-offs}
\begin{figure}[htbp]\centering
\begin{tikzpicture}[font=\small,>=Stealth]
\foreach \x/\name in {0/{Partial vision},3.8/{Targeted touch},7.6/{Updated model}}{
  \node[font=\small\bfseries,align=center] at (\x,2.25) {\name};
  \draw[dashed,thick] (\x,0.5) ellipse (1.14 and 1.35);
}
\draw[line width=1.2pt] (0,0.5) ++(0:1.14 and 1.35) arc (0:180:1.14 and 1.35);
\foreach \a in {15,35,55,75,95,115,135,155,175}{
  \fill (0,.5) ++(\a:1.14 and 1.35) circle(.045);
}
\draw[->,thick] (-1.6,1.8)--(-.6,1.18);
\node[align=center] at (0,-1.27) {Visible arc; hidden\\geometry ambiguous};
\draw[->,thick] (5.27,-.55)--(4.62,-.48);
\draw[fill=black!25] (5.28,-.7) rectangle (5.65,-.4);
\foreach \a in {290,315,340}{\fill (3.8,.5) ++(\a:1.14 and 1.35) rectangle ++(.07,.07);}
\node[align=center] at (3.8,-1.27) {Local surface and\\free-space constraints};
\draw[thick] (7.6,.5) ++(0:1.14 and 1.35) arc(0:180:1.14 and 1.35);
\draw[thick] (7.6,.5) ++(290:1.14 and 1.35) arc(290:360:1.14 and 1.35);
\foreach \a in {290,315,340}{\fill (7.6,.5) ++(\a:1.14 and 1.35) rectangle ++(.07,.07);}
\node[align=center] at (7.6,-1.27) {Measured regions solid;\\unobserved regions dashed};
\draw[->,thick] (1.25,.5)--(2.45,.5);
\draw[->,thick] (5.01,.5)--(6.32,.5);
\end{tikzpicture}
\caption{Iterative geometric perception in two dimensions: visual samples constrain an accessible surface, selected contacts refine the hidden region, and unobserved surface hypotheses remain provisional. Schematic illustration, not an experimental reconstruction.}
\label{fig:geometry}
\end{figure}
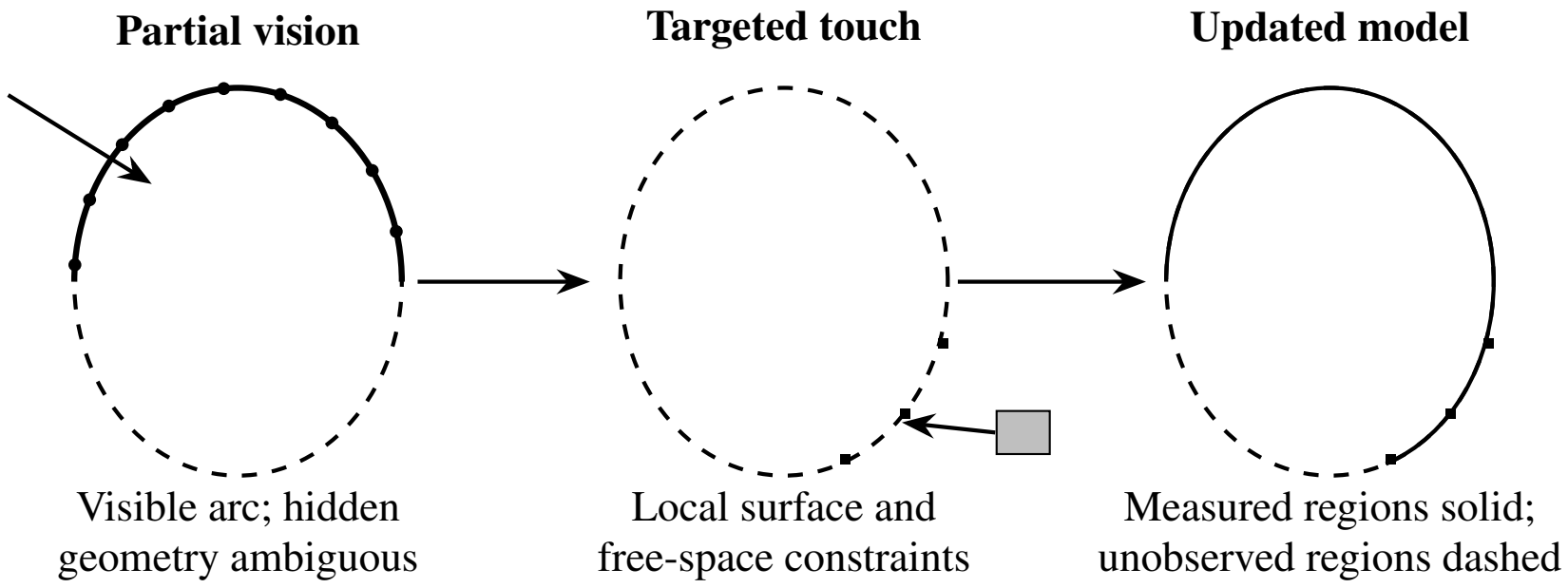

Figure~\ref{fig:geometry} illustrates the distinction between an observed surface and a model-supported completion.
Point clouds retain measured surface positions and are convenient for registration. Occupancy grids represent free, occupied and unobserved space, although resolution grows expensive in three dimensions. Gaussian process implicit surfaces offer a continuous representation with uncertainty \cite{dragiev2011gaussian,gpis11}; their computational burden motivates approximation or local models. Neural implicit functions and learned shape priors can infer plausible surfaces from incomplete measurements \cite{comi2024touchsdf}. Their completions must be separated from directly measured geometry, especially for previously unseen object categories. The ability to generate a plausible completion should not be mistaken for knowledge that an unseen cavity or handle actually exists.

Superquadrics \cite{barr_sq,liu2022robust} provide compact geometric hypotheses for many everyday objects. A superellipsoid with scales $a_x,a_y,a_z>0$ and positive exponents $\epsilon_1,\epsilon_2$ is defined by
\begin{equation}
\left[\left|\frac{x}{a_x}\right|^{2/\epsilon_2}+\left|\frac{y}{a_y}\right|^{2/\epsilon_2}\right]^{\epsilon_2/\epsilon_1}+\left|\frac{z}{a_z}\right|^{2/\epsilon_1}=1.
\end{equation}
Such a primitive has five shape parameters and six pose degrees of freedom before symmetry considerations. Compactness supports uncertainty estimation and rapid planning, whereas fine concavities, thin structures and complex topology may require multiple primitives or richer representations.

\subsection{Probabilistic look-and-touch reconstruction}
A probabilistic shape-estimation method \cite{duttashape} integrates visual and tactile point observations under a superquadric surface model. A useful abstraction of its modality-specific Gaussian--uniform observation model is
\begin{equation}
p(o^m\mid \mu)=w_0\frac{\mathbf{1}_{B}(o^m)}{V}+(1-w_0)\mathcal N(o^m;\mu,\sigma_m^2 I_3),\quad m\in\{v,\tau\},
\end{equation}
where $B$ is a bounded cuboid of volume $V>0$, $0\leq w_0\leq1$, and $\sigma_m>0$. In the underlying shape model the inlier centroid is uniform with respect to surface area on the superquadric $\mathcal S_\theta$. The corresponding normalized marginal density is
\begin{equation}
p(o^m\mid\theta)=\frac{w_0\mathbf{1}_{B}(o^m)}{V}+\frac{1-w_0}{A_\theta}\int_{\mathcal S_\theta}\mathcal N(o^m;\mu,\sigma_m^2 I_3)\,dA(\mu),
\end{equation}
where $A_\theta>0$ is surface area. This idealized density assumes uniform sampling of latent inlier centroids; that assumption can fail when visibility, contact accessibility or the choice of action biases the sampling. The Gaussian component is supported on all of $\mathbb R^3$, not truncated to $B$. The shared outlier weight and modality-specific isotropic variances follow the source model. This formulation illustrates why fusion should account for the different uncertainty of the two measurement processes. The method uses learned noise estimates and selects between visual exploration and tactile exploration using modality-specific information gain. Its compact shape estimate also initializes later interaction for inference of physical properties. The approach is suited to low-dimensional geometry, not an unrestricted solution to reconstruction of arbitrary topology.

\subsection{Dense-to-sparse alignment and pose estimation}
Registration seeks a rigid transformation $T=(R,t)\in SE(3)$ relating measurements in different frames. With fixed correspondences $\mathcal C$, positive semidefinite residual weighting matrices $W_{ij}$ (inverse covariances when positive definite and appropriately calibrated) and a nondecreasing robust loss $\rho$ on squared residuals, a representative point-to-point objective is
\begin{equation}
\min_{R\in SO(3),t}\sum_{(i,j)\in\mathcal C}\rho((Rp_i+t-q_j)^\top W_{ij}(Rp_i+t-q_j)).
\end{equation}
Classical rigid alignment and ICP provide foundations \cite{horn1987closed,besl1992method}; robust estimation, learned descriptors and overlap-aware matching address outliers and partial overlap \cite{yang2020teaser,huang2021predator}. Sparse tactile contacts introduce special degeneracies: a single point cannot determine orientation, point-to-plane residuals on a single plane leave in-plane translation and rotation about its normal unconstrained (three noncollinear known point-to-point correspondences can instead determine a rigid transform), and repeated symmetric features can create multiple valid hypotheses. Dense visual sampling does not automatically resolve these difficulties if the visible and touched regions do not overlap. Murali et al. developed active visuo-tactile point cloud registration and sequential shared perception for robust object pose estimation \cite{murali2021active,muraliShared2025}. The earlier study decouples rotation from translation in a quaternion filter and reports sequential estimation with at most 15 tactile points in its experimental setting. Its information-driven contact selection exploits the computational economy of the linear update. The later study on shared perception extends the estimation problem to clutter and category-level geometry. The distinction matters: a sparse registration method presupposes a suitable reference surface, whereas reconstruction must also address uncertainty in that reference. An informative contact for pose disambiguation may contribute little to overall surface coverage. Instance-level estimation assumes a known object model, while category-level methods must account for shape variation and scale \cite{wang2019normalized,lee2021category}. Model-free tracking is a separate problem: BundleTrack estimates the pose of novel objects over time without requiring an instance- or category-level 3D model \cite{wen2021bundletrack}. Symmetry-aware pose metrics and separation of translation, rotation and scale errors are necessary for meaningful evaluation.

\subsection{Active reconstruction of difficult objects}
Tactile contacts can constrain optically challenging regions; visual observations provide global context for choosing contact locations. Active shape perception has been investigated using tactile and visuo-tactile exploration, implicit surfaces and learned geometry \cite{bierbaum2007haptic,suresh2022shapemap,rustler2023efficient,murali2023touch}. An exploration policy must consider expected surface coverage, uncertainty reduction and mechanical feasibility, rather than uniformly sampling contact points. The study in \cite{murali2023touch} specifically addresses active tactile-based category-level transparent object reconstruction. It illustrates the distinction between category-conditioned shape completion and direct contact evidence: inferred surfaces should remain revisable as contacts are acquired. For transparent objects, missing visual depth should be represented as missing or unreliable evidence, not as measured free space. For deformable objects, reconstruction must specify the reference loading state. Comparing shapes measured under different forces without accounting for deformation may confound geometry and compliance.

\subsection{Shared geometry in clutter}
A central difficulty in visuo-tactile perception is establishing which physical surface generated each measurement. Appearance similarity alone is inadequate: two fingers touching different regions of an object may produce nearly identical local patches, while the corresponding external image pixels may differ substantially. Spatial fusion therefore starts with the geometry of the acquisition process. A calibrated camera provides rays or depth samples, whereas a tactile sensor supplies a contact location, a surface normal, a patch of local geometry or a distribution over such quantities. The robot's kinematic chain connects these observations to a common frame. A useful distinction is between registration of sensors, registration of objects and tracking of objects after contact. The first is a calibration problem, the second is an inference problem over relative transformations, and the third requires a model of motion.

\subsection{Registration with unequal sampling densities}
The classical absolute orientation problem assumes known correspondences between point sets \cite{horn1987closed}. Iterative closest point instead alternates correspondence assignment and rigid transformation estimation \cite{besl1992method,pomerleau2013comparing}. In visual--tactile registration, a large depth map may be matched against a few contacts, so the closest-point rule can favor an incorrect surface with similar local geometry. One-sided correspondence from tactile evidence to the visual model avoids penalizing surfaces that have not yet been touched. However, contact locations near edges can be highly sensitive to calibration and compliance. Normal consistency, robust losses and explicit outlier hypotheses are useful supplements to point distance. Global methods such as TEASER and learned correspondence methods including 3DMatch and PREDATOR offer alternative initialization strategies \cite{yang2020teaser,zeng20173dmatch,huang2021predator,gentner2023gmcr}. Their performance on ordinary overlapping visual scans does not establish equivalent performance on sparse tactile measurements.

For tactile points $q_i$ and a model surface $S$, a point-to-plane residual at a candidate correspondence $p_i$ is $r_i=n_i^\top(Rq_i+t-p_i)$. A local pose correction may minimize $\sum_i\rho(r_i^2/\sigma_i^2)$, where $\sigma_i$ incorporates calibration and contact localization uncertainty. The resulting linearized system can be singular. A flat contact patch does not determine translations within its plane or rotation about its normal. Contacting a second nonparallel face can remove some of these ambiguities. A method that returns a precise estimate from a single plane is often relying on a prior rather than new information. This explains why contact planning should be sensitive to the geometry of the pose posterior.

\subsection{Known instances, categories and unseen shapes}
Instance-level estimators assume access to a model of the specific object. Category-level approaches instead establish a canonical coordinate system across objects that share broad structural characteristics. NOCS and subsequent category-level pose methods illustrate the visual side of this problem \cite{wang2019normalized,chen2020learning,tian2020shape,liu2022catre}. The resulting estimate may include scale as well as rotation and translation. A canonical model of a mug, for example, can constrain its body axis even when its handle is occluded, but the absence of a visible handle does not establish its position. Contact on the handle may resolve an otherwise ambiguous orientation. When the instance deviates from the category prior, the inference problem must allow changes to the shape rather than forcing measurements into an incorrect template. A shared visuo-tactile system addresses this situation through coordinated perception and physical rearrangement \cite{muraliShared2025}. Its relevance is the joint treatment of occlusion, scene access and object pose, not simply the addition of a tactile feature vector.

\subsection{Pose in the hand and during contact transitions}
Once the object is grasped, external camera visibility often decreases. The gripper configuration constrains object location but cannot by itself determine relative motion caused by slip. Pose measurements expressed in the hand frame and world frame have different error sources. A tactile update should be conditional on whether the observed patch remains attached to the same material point. A zero-shot pose estimation approach uses physical feasibility and test-time correction of visual predictions using contact and proprioceptive observations \cite{li2025vitazero}. A separate study proposes reliability-dependent visual--tactile fusion and tests it on in-hand pose datasets \cite{wu2026causalpose}. These strategies address distinct weaknesses of purely visual inference: incompatibility with contact constraints and unreliable cross-modal correlations. Their reported results are not directly comparable because the underlying pose models, datasets and test protocols differ. Another recent preprint combines Bayesian object classification and pose inference with contact and free-space evidence, choosing subsequent touches from the joint belief \cite{zheng2026bayesian}. This highlights the importance of negative observations: an unobstructed trajectory can exclude candidate object volumes even when the sensor has not touched anything.

\subsection{Reconstruction under missing and contradictory measurements}
\paragraph{Completion is not measurement.}
Visual shape completion estimates unseen geometry from observed depth and category knowledge \cite{schnabel2009completion,bohg2011mind}. Active view planning seeks camera positions that make unexplored surfaces visible \cite{delmerico2018comparison,zeng2020view}. Contact exploration is valuable when further viewing cannot reveal a region because of optical properties or physical enclosure. Gaussian process implicit surfaces offer a representation in which a contact constrains a level set and uncertainty can guide acquisition \cite{dragiev2011gaussian}. Neural implicit approaches supply learned shape priors and expressive continuous surfaces, while point-based methods offer a direct record of measurements. A reconstructed mesh should distinguish geometry supported by observations from geometry inferred primarily through prior knowledge. Otherwise a visually plausible completion can be mistaken for an accurate model.

Surface error and occupancy error address different questions. A tactile contact supports the presence of a surface near the estimated contact point. A traversed, collision-free region can constrain where solid material cannot be, subject to the swept probe volume and pose uncertainty. A broad deforming contact does not justify a point constraint of arbitrary precision. When the object moves during probing, register observations at their acquisition poses before interpreting either form of evidence.

\paragraph{Transparent objects and learned priors.}
Depth sensors may return invalid measurements or background geometry at transparent surfaces. Such samples are qualitatively different from ordinary additive depth noise. Category-level reconstruction from active tactile sampling provides an alternative to unreliable optical depth \cite{murali2023touch}. An appropriate comparison should include visual-only completion, fixed touch trajectories and adaptive contact selection at identical interaction budgets. A more recent diffusion-based approach conditions diffusion-based shape reconstruction on tactile observations and uses a learned exploration policy \cite{wang2025touch2shape}. A generative prior can propose plausible shapes from limited data; its diversity should not be confused with calibrated uncertainty about a particular object. When a completed surface is used to plan a grasp, the cost of a false protrusion or missed obstacle is more relevant than average mesh similarity alone.

\section{Recognition and cross-modal representation learning}
Object recognition can target instance identity, category, material or a functional attribute. Early artificial-skin experiments on a humanoid explored surface properties, weight and compliance using coordinated arm motions and appropriate force or vibration descriptors \cite{kaboli2014humanoidprops}. Classical tactile recognition often uses handcrafted descriptors or exploratory procedures; learned representations can exploit richer spatiotemporal signals \cite{ral-mohsen,kaboli2018robust,kaboli2015hand}. Deep visuo-tactile recognition and tactile understanding from visual and haptic data provide learned alternatives \cite{liu2017deep,gao2016deep}. Combining visual and tactile features can improve recognition when modalities supply complementary evidence, but improvements should be tested under missing modalities and changed acquisition conditions rather than only on complete paired inputs.

Cross-modal learning encompasses several distinct objectives. Transfer learning uses knowledge obtained from a source modality to improve a target modality \cite{falco2019transfer,murali2022deep,murali2022towards}. Alignment constrains related sensory samples to occupy nearby locations in a common representation. Cross-modal generation predicts a missing sensory observation \cite{xi2024cm}. Cross-modal material perception transfers information for material recognition \cite{zheng2019cross}. Cross-modal priors transfer probabilistic expectations about underlying states, which subsequent evidence can confirm or contradict \cite{duttacm,duttaCMLF2026}. The distinction is important because two modalities may share semantic or physical structure while retaining information unavailable to the other. The visual appearance of two containers can be identical even when their masses differ; a deterministic vision-to-force translation cannot recover this missing evidence. A conditional distribution over potential outcomes is more appropriate than a single confident prediction.

The active transfer experiment in \cite{murali2022deep} is noteworthy for its separation of the acquisition and deployment platforms. Labeled visual point clouds were collected with a Franka Panda; a UR5 equipped with a three-axis tactile array acquired the target observations. Unsupervised adaptation reduced the discrepancy between visual and tactile features derived from point clouds, followed by active tactile recognition of previously untouched objects. This protocol differs from supervised fusion of paired images and touch: the target robot must recognize objects without a new labeled tactile training set. The evidence supports recognition transfer in that setting, but not transfer of a force controller or estimation of an intrinsic material constant.

Contrastive training with paired observations can learn associations across modalities. However, temporal proximity is an imperfect indicator of shared content, and negatives drawn from different actions or objects may inadvertently encourage shortcut features. A practical evaluation should vary sensor, object instance and interaction independently. The ability to predict a tactile representation from vision does not demonstrate that the model will infer friction under a new contact geometry. Likewise, a classification gain after cross-modal pretraining does not establish improved physical prediction or manipulation performance.
\subsection{Prediction beyond feature concatenation}
The distinction between sensory association and forecasting is especially important when tactile measurements depend on action. Prior tactile experience can be reused across exploration conditions and unfamiliar objects \cite{icra-mohsen,feng2018active,kaboli2018active,kaboli2019auro}. Generalization must nevertheless be tested under changing contact geometry and motion, since the tactile distribution shifts even when the object category does not.

Three learning problems deserve separate evaluation. The first is correspondence: identify whether two observations belong to the same object or surface region. The second is transfer: learn a task using labels in one modality and test with another. The third is prediction: forecast a modality-specific measurement at a specified future contact. A shared embedding can solve the first while being insufficient for the third. For example, a representation that is invariant to contact load may support recognition but cannot predict deformation at a new load without a separate force input. An action-conditioned model $p(y^\tau_{t+1}\mid y^v_{1:t},y^\tau_{1:t},a_t)$ should be tested at previously unobserved loads and approach directions. The reverse prediction is useful when touch identifies a local geometry that constrains visually occluded portions of a model. Neither direction should be assumed invertible.

Recent sequential multimodal learning extends this distinction. A 2026 preprint uses temporal alignment, a conditional latent model and auxiliary predictions of tactile depth changes \cite{xu2026vtmuse}. Its manipulation experiments motivate testing temporal context separately from representation capacity. Another study jointly forecasts visual and tactile responses during robot pushing and reports benefits in situations where physical differences are not apparent visually \cite{mandil2026spots}. These studies illustrate different uses of predictive learning: supporting a policy with sequential representations and explicitly forecasting future sensory evidence. A meaningful comparison would hold the action distribution and prediction horizon constant, then assess errors in object motion, contact timing and physical inference separately.

\section{Interactive perception of rigid-object dynamics}
\subsection{Physical parameters and informative excitation}
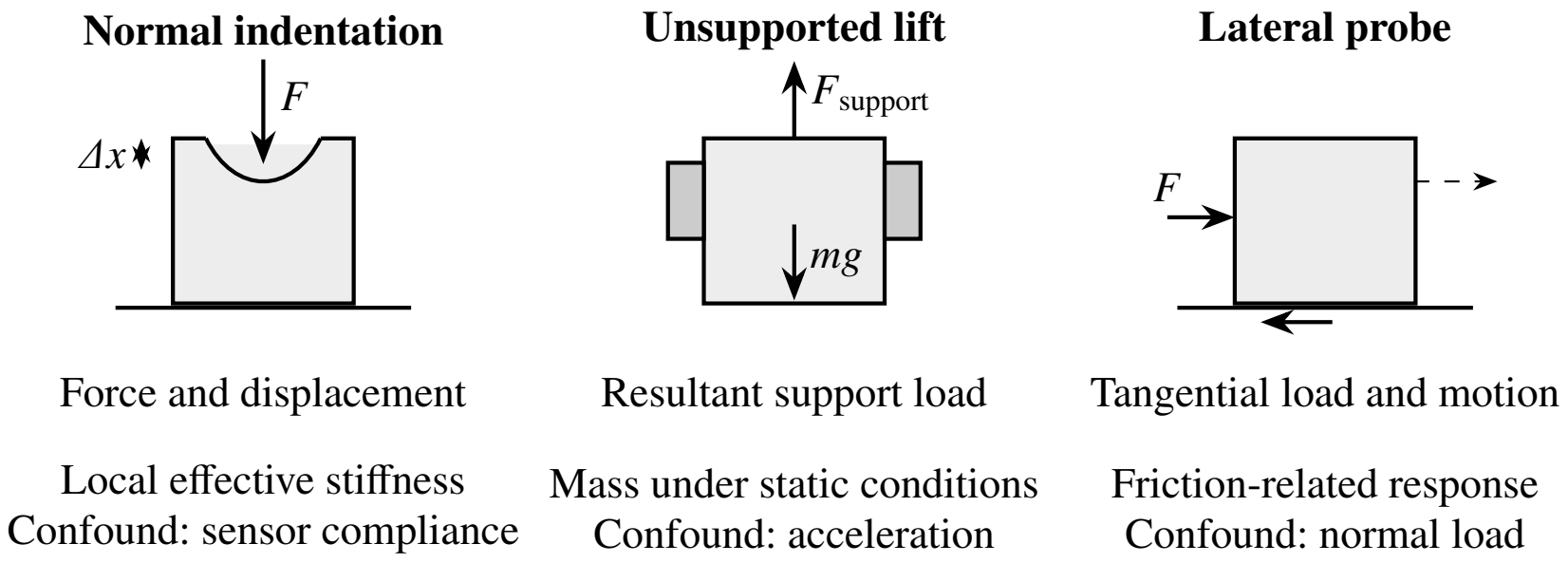
\begin{figure}[htbp]\centering
\begin{tikzpicture}[font=\small,>=Stealth]
\foreach \x/\name in {0/{Normal indentation},3.7/{Unsupported lift},7.4/{Lateral probe}}{
  \node[font=\small\bfseries,align=center] at (\x,2.15) {\name};
  \draw[thick,fill=black!7] (\x-.63,.25) rectangle (\x+.63,1.4);
}
\draw[thick,white,line width=2.4pt] (-.40,1.4)--(.40,1.4);
\draw[thick] (-.4,1.4).. controls (-.2,1.0) and (.2,1.0)..(.4,1.4);
\draw[thick,->] (0,1.95)--(0,1.22) node[pos=.35,right] {$F$};
\draw[<->] (-.85,1.4)--(-.85,1.18) node[midway,left] {$\Delta x$};
\draw[thick] (-1.03,.22)--(1.03,.22);
\node[align=center] at (0,-.4) {Force and displacement};
\node[align=center] at (0,-1.18) {Local effective stiffness\\Confound: sensor compliance};
\draw[thick,fill=black!20] (2.82,.7) rectangle (3.07,1.23);
\draw[thick,fill=black!20] (4.33,.7) rectangle (4.58,1.23);
\draw[->,thick] (3.7,1.4)--(3.7,1.94) node[pos=.55,right] {$F_{\rm support}$};
\draw[->,thick] (3.7,.8)--(3.7,.27) node[midway,right] {$mg$};
\node[align=center] at (3.7,-.4) {Resultant support load};
\node[align=center] at (3.7,-1.18) {Mass under static conditions\\Confound: acceleration};
\draw[thick] (6.37,.22)--(8.43,.22);
\draw[->,thick] (6.3,.85)--(6.77,.85) node[pos=0,above] {$F$};
\draw[->,thick] (7.45,.12)--(6.95,.12);
\draw[dashed,->] (8.02,1.1)--(8.6,1.1);
\node[align=center] at (7.4,-.4) {Tangential load and motion};
\node[align=center] at (7.4,-1.18) {Friction-related response\\Confound: normal load};
\end{tikzpicture}
\caption{Examples of action-dependent physical observability. The property accessible in each idealized probe depends on the force, motion, reference conditions and contact model; these are not direct estimates of intrinsic material constants. The illustrated probes are schematic.}
\label{fig:properties}
\end{figure}

Figure~\ref{fig:properties} contrasts three probes with different observability and confounding conditions.
Physical interaction creates observations that are absent during passive viewing. A rigid object can be described by a pose and velocity, mass, center of mass, inertia tensor, friction parameters and, where applicable, joint configuration and mechanical constraints. Classical system identification estimates parameters through known inputs and measured responses \cite{ljung1998,atkeson_86}. For constant mass and with velocity measured at the center of mass, a rigid-body force balance is $m\dot v=\sum_i f_i+mg$ and, in a body-fixed frame with constant inertia $I$ about the center of mass, Euler\textquotesingle s rotational balance is $I\dot\omega+\omega\times(I\omega)=\sum_i(r_i\times f_i+\tau_i)$. Here $r_i,f_i,\tau_i$ are expressed in that frame; $\tau_i$ denotes any applied contact couple. The translational equation uses world-frame forces, including support reactions, and gravitational acceleration $g$. These equations do not imply that mass and inertia are identifiable from any arbitrary trajectory. Unknown support reactions, changing contacts, uncertain friction and limited excitation can make the inverse problem underdetermined.

Pushing is useful for observing translation, rotation and support friction, while pulling or lifting can alter support constraints and reveal different aspects of mass distribution. A quasistatic sliding experiment may reveal a combination of friction and normal load rather than independently identifying both quantities. Similarly, an observed rotation about a contact point may reflect geometry, inertia, friction or articulation. A reliable estimator must represent ambiguity rather than force every observation into an assumed single explanation. Early and contemporary work on pushing, physical parameter estimation and learned dynamics illustrates these issues \cite{mason1986mechanics,lynch1992manipulation}. Tactile exploration of mass distribution is addressed by the robotic exploration study in \cite{kaboli_com_17}; learning object motion from physical interventions and graph-based dynamics modeling are addressed in \cite{agrawal2016learning,sanchez2018graph,sanchez2020learning}. A complementary line of work uses simulated tactile observations and image translation to transfer manipulation policies to physical robots \cite{church2022tactile}, rather than directly identifying physical parameters.

\subsection{Active dual differentiable filtering}
The active dual differentiable filtering approach \cite{dutta2025predictive,dutta2023push} addresses unknown rigid objects with homogeneous, heterogeneous and articulated structures. It combines initial shape exploration, action-affordance selection and learned state and parameter inference from visual RGB-D observations and contact forces. A graph neural network represents interacting components, providing an inductive bias for relational dynamics. The dual estimation strategy separates evolving kinematic states from persistent or slowly varying physical parameters, while allowing each estimate to inform the other.

In a conceptual dual filter, the joint transition may be written $p(k_{t+1},\theta_{t+1}\mid k_t,\theta_t,u_t)$, where $k_t$ denotes the dynamic component of the state and $\theta_t$ the physical parameters. A factorized approximation $b_t(k,\theta)\approx b_t^k(k)b_t^\theta(\theta)$ is computationally convenient but may neglect important posterior correlations. Learned transition and observation models can improve flexibility, yet introduce uncertainty from training distributions. The source method uses an $N$-step planning strategy based on information gain to select pushes and pulls. The robotic experiments concern planar pushes and pulls on homogeneous, heterogeneous and articulated objects \cite{dutta2025predictive}. For homogeneous objects, the graph variants with active and uniform action selection yield normalized errors of $0.17\pm0.05$ and $0.29\pm0.05$ for friction, $0.11\pm0.05$ and $0.07\pm0.04$ for mass, and $0.07\pm0.05$ and $0.11\pm0.05$ for center of mass, respectively (Table I of the source; reported mean and spread). The same choice of action can help distinguish one property without improving another. The study also evaluates tracking, goal-directed interaction and detection of environmental change \cite{dutta2025predictive}. These tasks expose the value of jointly updating dynamic state and persistent parameters. The planar setting restricts the evidence for general three-dimensional inertial identification, however. In particular, inferring the full inertia tensor would require rotational excitation outside a single plane.

A workshop contribution on articulated-object property estimation \cite{dutta2024articulatedworkshop} preceded the more extensive journal study; it is discussed here as part of that research trajectory rather than as an independent replication. A graph can represent contacts and joints between object components. Its interpretation depends on which links and degrees of freedom the model permits. A model tested on revolute joints has not necessarily been tested on prismatic, compound or flexible joints. To test transfer across object topologies, hold out joint types or link arrangements and report both parameter error and interval coverage.

\section{Predictive cross-modal perception of nonrigid objects}
\subsection{From physical labels to latent dynamical inference}
Nonrigid object perception is more difficult than rigid-body estimation because the relevant properties may vary over space, time, strain rate and loading history. Stiffness measured at one location or force level does not necessarily describe the entire object. A container filled with liquid, for example, can exhibit changing shape and mass distribution; a fabric may have anisotropic bending and stretching behavior. Simple classifiers can distinguish known materials yet fail to predict the response of an unfamiliar object to a novel grasp. Prior research addresses tactile and multimodal material perception, deformation and action-dependent inference \cite{yuan2017connecting,scimeca2022action}. The environment and sensor morphology can alter the tactile response \cite{costi2022environment,hughes2021online}, whereas fabric and texture recognition studies focus on discrimination from exploratory measurements \cite{wang2022fabric,shao2023haptic}.

A learned state-space model can represent dynamics that an explicit contact model omits. Retain independently measurable quantities, such as object pose or resultant force, when the task needs values in physical units. A latent coordinate used for predicting the next signal has no physical interpretation until its relation to an independently measured quantity is established.

\subsection{Bidirectional cross-modal latent filtering}
A cross-modal latent filtering approach described in a preprint \cite{duttaCMLF2026} structures latent state inference around directly and indirectly observable quantities and modality-specific representations. Grasping, lifting and rotation provide observations of deformation and contact forces as well as visual changes. The model learns cross-modal priors that transfer expectations between visual and tactile latent states and updates those expectations as new evidence arrives. This differs from a static concatenation architecture, because the inference is sequential and includes structured predictions about sensory consequences.

A schematic set of conditional factors uses latent geometry and motion $z_t^v$, contact-related states $z_t^\tau$ and persistent latent properties $y_t$. One possible model is
\begin{align}
p(y_{t+1}\mid y_t,u_t),\qquad
p(z_{t+1}^v,z_{t+1}^\tau\mid z_t^v,z_t^\tau,y_{t+1},u_t),\\
p(o_{t+1}^v\mid z_{t+1}^v),\qquad p(o_{t+1}^\tau\mid z_{t+1}^\tau).
\end{align}
These factors distinguish the pre-contact tactile forecast from the subsequent state update. The reduced formulation illustrates the principle; the implemented architecture is described in \cite{duttaCMLF2026}. A cross-modal prior can influence the forecast without making the two likelihoods interchangeable.

The experimental design of the cross-modal filtering study is particularly informative. It uses 75 configurable objects whose geometry, mass, stiffness and surface characteristics can be varied. Four grip-force settings and four motion settings, each repeated three times, provide 3,600 interaction trajectories. Learned visual--physical associations are then challenged with six deliberately unusual objects. The source also estimates properties by regression from the learned states rather than equating latent coordinates directly with a physical quantity. This experimental structure separates learning a cross-modal association from correcting it after contact; the relatively controlled object family and model-dependent visual segmentation nevertheless limit extrapolation to unconstrained manipulation. The segmentation uses a pre-estimated shape and assumes negligible relative movement within the grasp, so the protocol should not be read as a general test under gross slip \cite{duttaCMLF2026}.

The cross-modal filtering study compares latent property regression with and without cross-modal connections and perturbs the preprocessed inputs. Under its nominal condition, Table~1 reports scaled stiffness errors of $7.9\pm2.8$ and $9.8\pm4.3$ with and without those connections, respectively; under dropout probability 0.35 the corresponding errors are $9.5\pm2.6$ and $10\pm3.2$ (source-reported mean and spread). The scale, conditions, and test task matter: these are errors from regressing properties from the inferred states and are not percentages of successful grasps or tests of physical sensor dropout in a deployed controller \cite{duttaCMLF2026}. When appearance and material response disagree, the cross-modal prior can bias the estimate. The relevant test is whether the error falls once contradictory evidence is available. Latent regression establishes association under the test protocol; interventions that separate correlated physical properties are needed for a causal interpretation.

\section{From transferable tactile representations to predictive world models}\label{sec:worldmodels}
The earlier sections distinguish inference about a particular object from learning across objects. This distinction becomes especially consequential when pretraining is used to amortize the cost of collecting tactile training data. A reusable encoder may improve recognition or pose estimation, whereas a transferable dynamics model must predict how a new interaction changes the object and contact. A tactile action model goes further by selecting or generating an executable command. The three may share an architecture and training data; none is a sufficient substitute for the others.

\subsection{Sensor-specific observations and shared physical representations}
A physical state may generate different observations on two sensing devices. For example, a normal contact can produce spatial deformation in an optical imager, resistance changes in a textile and a resultant force in a transducer. A shared representation need not make these signals numerically comparable. Let $s_t$ denote a shared physical state and $d_t^j$ a device-specific state, including local mechanical and readout conditions for device $j$. A useful observation model is $p(o_t^j\mid s_t,d_t^j,u_{t-1})$. A transfer experiment should determine which parts of $s_t$ are observable in each device, rather than enforce complete invariance to device identity. A representation useful for surface classification might ignore precisely the load dependence necessary for force control.

Self-supervised tactile pretraining offers a practical route to such representations. The optical-tactile study in \cite{higuera2024sparsh} uses over 460,000 images and evaluates a collection of downstream tasks, including force estimation and slip classification. The multi-sensor work in \cite{feng2025anytouch} combines static and dynamic observations across devices, evaluating transfer with paired multi-sensor data. These results address the heterogeneity of optical tactile devices; they do not imply that a representation trained with one transduction principle can recover information physically absent from another. Work on learning from tactile images, acoustic signals, motion and pressure \cite{higuera2025tacx} is particularly relevant to multimodal skins: different acquisition rates and complementary physical channels are part of the representation problem, not nuisance variables to eliminate indiscriminately. Device coverage, task-specific calibration and independent measurements of shared physical quantities are important to the interpretation of transfer experiments.

The training distribution matters as much as the loss. Human-acquired paired image and touch data from natural environments \cite{yang2022touchgo} support representation learning, cross-modal association and future tactile prediction. Such data broaden the diversity of objects and environments, but observation sequences without comparable robot action and force labels are not automatically sufficient to identify robot contact dynamics. Tactile datasets collected during manipulation should record actions, contact location, robot morphology, acquisition settings and the distinction between successful and failed interactions. Pretraining on successful trajectories alone can leave a model least reliable near the contact failures that matter most during autonomous operation.

\subsection{A taxonomy of predictive models}
The term \emph{foundation model} concerns reusable pretrained representations and must not be used solely because a model contains an encoder. The term \emph{world model} here denotes a predictive model of interaction-dependent state evolution, not merely a generator of plausible sensory images. An action model represents a conditional distribution over commands. The following taxonomy is based on the model's training target and interface with the robot rather than its parameter count (Table~\ref{tab:modeltaxonomy}).

\begin{table}[htbp]\centering\small
\caption{Functional taxonomy of reusable representations, predictive models and learned manipulation policies. Classes can coexist in one system.}
\label{tab:modeltaxonomy}
\begin{tabularx}{\textwidth}{@{}p{.22\textwidth}XX@{}}\toprule
Model family & Principal objective & Critical validation \\\midrule
Tactile encoder & Predict transferable touch features & Held-out objects, devices, and physical labels \\
Visuo-tactile representation & Align shared information while retaining private cues & Cross-modal transfer and contradictory observations \\
Tactile dynamics model & Predict contact evolution under actions & Future load, contact mode, and slip at stated horizons \\
Visuo-tactile world model & Forecast coupled geometry, motion and contact & Multi-step, action-conditioned physical consistency \\
Action model & Generate feasible contact-aware commands & Closed-loop task outcome under equivalent constraints \\\bottomrule
\end{tabularx}
\end{table}

A deterministic encoder can be a useful component of a stochastic state estimator. The encoder may preserve a compact representation of measured deformation while a separate likelihood captures sensor noise and ambiguity. In contrast, an embedding optimized solely to bring paired samples together can collapse differences that are essential to control. A useful ablation is therefore to compare frozen and adapted encoders both on downstream physical prediction and on the cost of acquiring a new calibration.

\subsection{Action-conditioned multimodal forecasting}
Consider a latent state $z_t$ that includes object motion, geometric or material hypotheses, and contact mode, and let $d_t$ describe relevant sensor state. A predictive model may factor successive dynamics and observations as
\begin{align}
p(z_{t+1},d_{t+1}\mid z_t,d_t,u_t),\
p(o_{t+1}^{v},o_{t+1}^{\tau}\mid z_{t+1},d_{t+1},u_t).
\end{align}
The joint observation distribution can retain correlations between modalities. It is not necessary to assume that a tactile image can uniquely reconstruct a visual scene or vice versa. A posterior over $z_t,d_t$ can be rolled forward under candidate commands using the associated distribution of realized inputs. Multiple futures, for example sticking and sliding at a proposed contact, should remain distinct when their probabilities influence a subsequent grasp decision. Errors can accumulate during repeated single-step prediction; thus both one-step and free-running predictions over the relevant control horizon warrant evaluation.

World models that predict visual and tactile outcomes provide a more direct route from sensory pretraining to contact-rich planning. The multitask study in \cite{higuera2026vtwm} compares visual-only and visuo-tactile predictions for physical consistency in sequential rollouts and includes planning experiments on robots. The study in \cite{mandil2026spots} investigates multimodal prediction in pushing; its value lies in distinguishing physically different object responses when visual appearance is ambiguous. More recent preprints explore unified tactile world-action models and the use of predicted sensory trajectories to augment training and evaluate candidate policies \cite{lou2026dreamtac,huang2026vitacworld}. These are complementary lines of evidence, not directly comparable common-benchmark results. For an action-generating system, it remains important to distinguish a gain caused by additional observations, increased data volume, a better forecasting loss, or a more effective planning procedure.

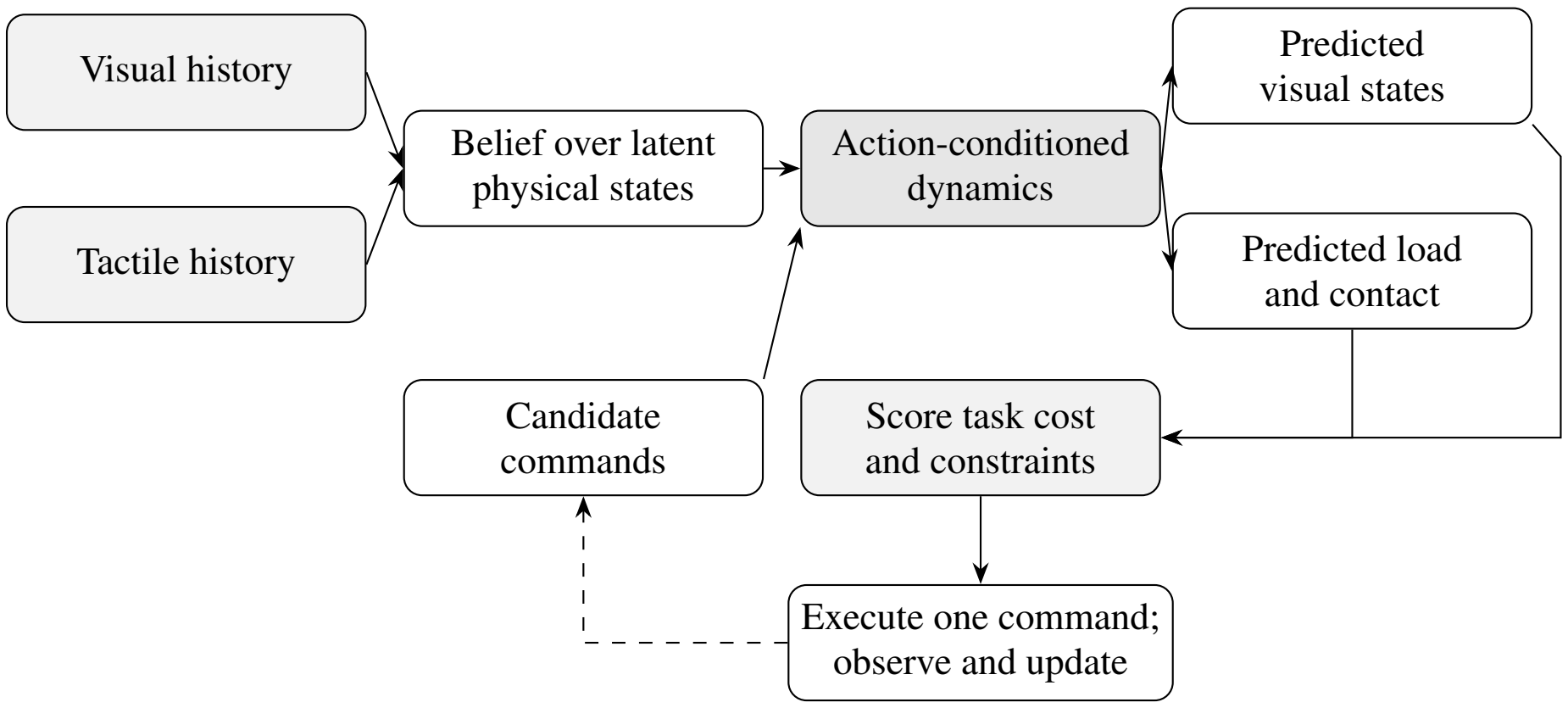
\begin{figure}[htbp]\centering
\begin{tikzpicture}[font=\small,>=Stealth,b/.style={draw,rounded corners,align=center,minimum height=9mm,minimum width=28mm}]
\node[b,fill=black!5] (v) at (0,2.8) {Visual history};
\node[b,fill=black!5] (t) at (0,1.3) {Tactile history};
\node[b] (e) at (3.1,2.05) {Belief over latent\\physical states};
\node[b] (a) at (3.1,-.05) {Candidate\\commands};
\node[b,fill=black!10] (p) at (6.2,2.05) {Action-conditioned\\dynamics};
\node[b] (vo) at (9.1,2.85) {Predicted\\visual states};
\node[b] (to) at (9.1,1.25) {Predicted load\\and contact};
\node[b,fill=black!5] (s) at (6.2,-.05) {Score task cost\\and constraints};
\draw[->] (v.east)--(e.west);\draw[->] (t.east)--(e.west);
\draw[->] (e.east)--(p.west);\draw[->] (a.north east)--(p.south west);
\draw[->] (p.east)--(vo.west);\draw[->] (p.east)--(to.west);
\draw[->] (vo.south east) -- ++(.22,-.25) |- (s.east);
\draw[->] (to.south) |- (s.east);
\node[b] (next) at (6.2,-1.65) {Execute one command;\\observe and update};
\draw[->] (s.south)--(next.north);
\draw[->,dashed] (next.west) -| (a.south);
\end{tikzpicture}
\caption{Conceptual visuo-tactile world-model planner. Forecasts are evaluated against decision and physical constraints; execution provides new measurements rather than treating predictions as ground truth. The diagram represents a generic architecture, not a specific experimental setup.}
\label{fig:world}
\end{figure}
An apparently realistic rollout may conceal erroneous contact force, interpenetration, or friction. Conversely, a model that accurately predicts only contact timing and load may be sufficient for insertion without reconstructing high-resolution camera frames. Independent physical measurements and task-specific tolerances provide the reference for assessing such forecasts. A rollout used for planning should also be tested on actions not selected by the behavior policy, since selecting an action by optimizing a faulty prediction can amplify a model's errors.

\subsection{Learning from interaction, demonstrations and simulation}
Learning from demonstration relieves the robot of some exploration burden, but teleoperation records the decisions of a human who may respond to information absent from the model input. Alignment between force, tactile frames, robot motion and demonstrated commands is particularly important near first contact or release. When the demonstration omits the sensed interaction force, a position-only imitation target may encode a trajectory that worked on one material while causing excessive load on another. Where appropriate, include a wrench or grip-force action channel, as studied in force-aware diffusion policies \cite{helmut2025farm}.

Simulation makes it possible to independently vary geometry, mass, contact stiffness and friction; these factors may be strongly correlated in a collected household-object dataset. It also makes otherwise rare contact failures available during training. However, contact simulation depends on the modeling assumptions and the specified sensor response. A realistic deformation image is not evidence that the underlying friction or force is correct. Image translation and domain adaptation can help reconcile simulated and real tactile observations \cite{church2022tactile}. The most informative evaluation holds out real sensor units, materials and loading histories and reports changes in actual task performance, not merely reduced simulated-to-real feature discrepancy.

\subsection{Prediction for decision making}
A predictive model supplies a conditional distribution over future states and observations; a policy turns that distribution into a physically feasible action. For a finite planning horizon $H$, one conceptual receding-horizon objective is
\begin{equation}
\min_{a_{t:t+H-1}}\mathbb E\left[\sum_{k=0}^{H-1}
\ell(x_{t+k},a_{t+k})+\ell_H(x_{t+H})\mid h_t\right],
\label{eq:mpc}
\end{equation}
where the expectation is conditional on the proposed command sequence and includes the resulting contact transitions. The cost may penalize missed progress, excessive load and uncertainty relevant to decisions. The optimization is subject to kinematic and actuator limits, as well as constraints on contact loads and damage. In receding-horizon control, the first command is executed, the estimate is updated using the new observations, and the problem is solved again.

A prediction horizon should be selected with respect to the rate at which the state evolves and the rate at which the robot can correct an error. When a forecast is slow relative to contact dynamics, a faster local controller must retain the ability to regulate force or interrupt the action. In this way, predictive planning complements rather than automatically replaces reactive tactile control.

\section{Interactive learning, action selection and sensorimotor exploration}
Interactive learning may improve the observation model, dynamics model, object representation or exploration policy. Supervised learning requires physical ground truth or task labels; self-supervised learning can exploit future observations, cross-modal correspondence and temporal consistency; model-based reinforcement learning can optimize action sequences using a learned transition model. These objectives should be distinguished from online inference: updating a belief about an individual object is not necessarily updating the model's parameters. The former can occur within a single episode, whereas the latter can incorporate experience across objects and tasks.

An important distinction is between exploring to estimate the current object and exploring to improve the model for future objects. Expected information gain about object state is an instance-level objective; information gain about model parameters is an objective for active learning. A robot can acquire a measurement that is informative for its current grasp but adds little to its training data. Conversely, an unfamiliar object may be valuable for model learning but unsafe or irrelevant to the immediate task. A hierarchical policy can allocate exploration budgets across these objectives, subject to physical limits and task urgency.

For tactile sensing, exploration actions determine not only where data are collected but which physical phenomena are excited. Lateral motion reveals friction and texture, normal indentation reveals compliance, and lifting can reveal mass. Induced vibration may improve observability of fine texture, as investigated in action-conditioned surface perception \cite{dutta2025tacser}; it must be evaluated against motion speed, load, sensor bandwidth and environmental vibration. Texture representation should distinguish physical features from the motion used to measure them. A classifier trained exclusively at a fixed sliding speed may be exploiting speed-dependent signal characteristics rather than transferable surface properties.

Palpation protocols should record the mechanical response of the sensor as well as that of the object. Without independent loading and displacement measurements, a model can confuse compliance of the sensor with compliance of the object.

\begin{table}[htbp]
\caption{Illustrative exploration primitives, their primary evidence and important confounds. The relationships are conditional on sensor configuration and object mechanics.}
\small\begin{tabularx}{\textwidth}{p{0.14\textwidth}XX}
\toprule Action & Information potentially acquired & Principal confounds and limitations\\\midrule
Look & Global shape, pose, visible surface, semantic category & Occlusion, illumination, invalid depth, viewpoint\\
Touch & Local surface geometry and contact location & Registration error, deformation, contact threshold\\
Push & Motion constraints, friction, mass distribution & Support reaction, unknown contact mode, quasistatic ambiguity\\
Pull & Articulation and constraint direction, response to tension & Attachment stability, friction and joint limits\\
Grasp & Contact stability, local compliance, slip & Grip force, contact placement, gripper compliance\\
Lift & Mass, center of mass and inertial response & Acceleration, gripper slip and load distribution\\
Slide/vibrate & Texture, roughness and signals that depend on friction & Speed, load, vibration transfer and sensor bandwidth\\
Palpate & Local stiffness and viscoelastic response & Indentation depth, strain rate, geometry and loading history\\\bottomrule
\end{tabularx}
\end{table}

\section{Grasping and manipulation as perception--action loops}\label{sec:grasp}
\subsection{Perceptually informed grasp selection}
Grasp planning has historically used shape, contact geometry and force-closure or related stability criteria, with learned methods expanding the range of objects and environments \cite{bohg2013data,lenz2015deep,levine2018learning}. Visuo-tactile sensing introduces an opportunity to correct a visually selected grasp once contact occurs \cite{cui2020grasp}. Self-supervised multimodal representations support a broader class of contact-rich tasks \cite{lee2019making}. Contact observations may reveal pose mismatch, incipient slip, unexpected compliance or an incorrect estimate of surface normals. The relevant objective is not maximum recognition accuracy in isolation but improved grasp stability and task completion.

A grasp decision can be expressed as a risk-sensitive expected reward over object hypotheses. If $g$ denotes a candidate grasp and $r(g,x)$ its task utility, one may select
\begin{equation}
g^*\in\arg\max_{g\in\mathcal G}\mathbb E_{x\sim b_t}[r(g,x)]\quad\text{subject to}\quad \Pr(D_g>D_{\max}\mid b_t,g)\leq\delta,
\end{equation}
where $\mathcal G$ is the feasible grasp set, $D_g$ is a random damage measure, $D_{\max}$ is an application-specific tolerance and $0\leq\delta\leq1$ is a risk budget. A separate failure constraint can be imposed. The probability integrates uncertainty in state and subsequent interaction; it is not guaranteed by an uncalibrated classifier. Where uncertainty is concentrated near prospective contact regions, a short tactile exploration may be more valuable than globally refining the complete surface. This provides a concrete connection between reconstruction accuracy and manipulation utility: the best reconstruction under a global geometric metric is not necessarily the most useful one for grasp planning.

\paragraph{Container example: selecting a probe.} If the container pose is uncertain, refine the likely contact patch before closing the gripper. If the main uncertainty is wall compliance, compare applied force with displacement at the selected site before attempting to lift. A lift clear of external support can constrain weight, but load sharing across the fingers and uncertainty in the wrist wrench limit conclusions about the location of the center of mass. If the contents move, revise the estimate during the task rather than extending a model with a fixed center of mass to all motions. The distinction between exploratory identification and feedback when the load is already changing is grounded in \cite{kaboli_com_17,dutta2025predictive,kaboli2016tactile}.

\subsection{Closed-loop tactile control and predictive adjustment}
Once contact occurs, tactile feedback can support force regulation, slip detection, regrasping and local motion correction. Manipulation of deformable objects with shifting mass distributions provides an early example of the need to adapt grip forces while accounting for changing mechanical conditions \cite{kaboli2016tactile}. Predictive models can anticipate a likely slip or excessive deformation and modify the command before a large error develops. Such predictive regulation should be tested against a reactive controller with comparable sensors, latency and control authority. A successful prediction at an offline time horizon does not establish that it is timely enough for real-time stabilization. Estimation and control can operate at different rates; slower global belief updates may guide planning while a faster local controller handles contact transients.

In-hand manipulation requires tracking object pose relative to moving fingers while contacts are gained, lost and repositioned. External vision can be occluded by the hand; touch offers relative constraints but depends on knowledge of finger kinematics and contact geometry. A filter must account for changing contact modes and the possibility that a local sensor detects sliding rather than rigid attachment. Multi-hypothesis tracking and contact-aware process models are therefore natural complements to geometric registration. Where a system assumes rigid contact, evaluation should explicitly include violations of that assumption.

\subsection{Non-prehensile and articulated manipulation}
Pushing, pulling and rearranging objects can simultaneously achieve a physical objective and expose previously occluded surfaces. Interactive perception exploits these coupled effects \cite{bohg2017interactive,stuber2020let,agrawal2016learning}. In dense clutter, moving one object can reveal another, but may also invalidate pose estimates for neighboring objects. Scene-level models should represent object dependencies and uncertainty over contact-induced motion. An articulation model can constrain future movement and guide the choice of a handle or direction of interaction \cite{sturm2011probabilistic,martin2022coupled}. Active visuo-tactile interactive perception for pose estimation in dense clutter \cite{murali_interactive} demonstrates the value of coupling physical rearrangement with state estimation. ArtReg extends the geometric problem to articulated objects and their manipulation \cite{murali2025artreg}; predictive physical inference examines how to estimate physical parameters. The two approaches therefore require different evaluations.

\subsection{Contact mechanics, incipient slip and adaptive force regulation}
A central requirement of stable manipulation is maintaining appropriate forces at the contact interface. In a simple Coulomb approximation with normal force $f_{n,i}\geq0$, tangential force $f_{\mathrm{tan},i}$ and coefficient $\mu_i$, contact $i$ satisfies
\begin{equation}
\|f_{\mathrm{tan},i}\|_2\leq \mu_i f_{n,i}.
\label{eq:frictioncone}
\end{equation}
The inequality is an idealized local friction constraint rather than an estimate of the spatial pressure distribution. It does not characterize torsional resistance of an extended patch, dynamic friction during sliding, adhesion or viscoelastic deformation. Increasing grip force may enlarge the friction margin but also increase contact pressure and the risk of damage. For a static, symmetric two-finger pinch with vertical tangential loading, equal normal forces $N$, no other support and a centered mass $m$, the ideal necessary condition is $2\mu N\geq mg$. A real grasp may require a larger margin because of acceleration, unequal load sharing, rotational moments or uncertainty about friction. For compliant or fragile objects a permissible force interval may be empty; the appropriate response is then to change the contact configuration or decline the lift, not simply increase force.

Incipient slip describes partial relative motion within a contact patch before gross relative displacement of the object becomes evident. Distributed strain or marker motion can provide evidence of such a transition, whereas a resultant load sensor cannot necessarily localize a slipping subregion. Vibration offers complementary dynamic evidence, but can be confounded by joint motion or external disturbance. The study in \cite{dong2018incipient} analyzes spatial motion patterns and uses early slip feedback in contact-force regulation during cap manipulation. A learning-based approach \cite{wang2023papillarray} tests transfer of slip detection to a different robotic gripping environment. Another line of work actively excites a soft sensing interface to improve the observability of local slip phenomena \cite{komeno2024incipient}. Unlike these active sensing techniques, prediction before measurable partial motion requires estimating a future event from the available load and proposed motion.

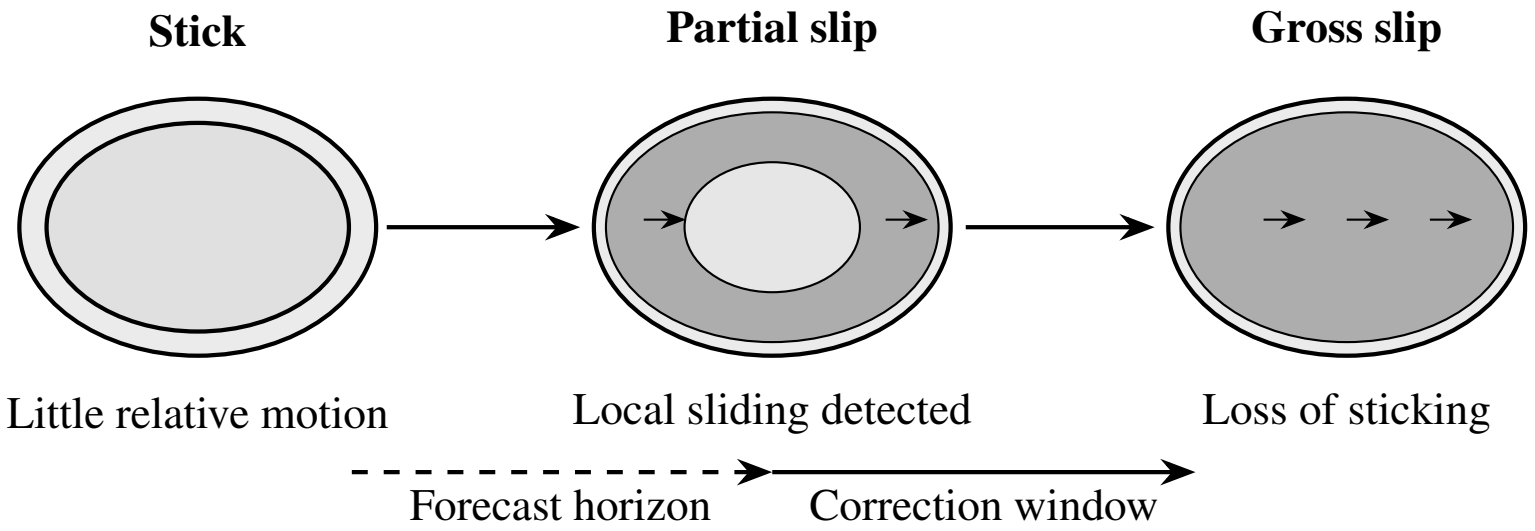
\begin{figure}[htbp]\centering
\begin{tikzpicture}[font=\small,>=Stealth]
\foreach \x/\name in {0/Stick,3.8/{Partial slip},7.6/{Gross slip}} {
 \node[font=\small\bfseries] at (\x,1.8) {\name};
 \draw[thick,fill=black!8] (\x,0.5) ellipse (1.18 and .85);
}
\draw[thick,fill=black!12] (0,.5) ellipse (1.0 and .69);
\draw[fill=black!32] (3.8,.5) ellipse (1.1 and .76);
\draw[fill=black!10] (3.8,.5) ellipse (.58 and .43);
\draw[fill=black!32] (7.6,.5) ellipse (1.1 and .76);
\foreach \x in {2.95,4.55,7.05,7.6,8.15}{\draw[->] (\x,.55)--++(.28,0);}
\draw[->,thick] (1.25,.5)--(2.53,.5);
\draw[->,thick] (5.08,.5)--(6.33,.5);
\node[align=center] at (0,-.73) {Little relative motion};
\node[align=center] at (3.8,-.73) {Local sliding detected};
\node[align=center] at (7.6,-.73) {Loss of sticking};
\draw[<-,dashed,thick] (3.8,-1.12)--(1.0,-1.12) node[midway,below,align=center] {Forecast horizon};
\draw[->,thick] (3.8,-1.12)--(6.6,-1.12) node[midway,below,align=center] {Correction window};
\end{tikzpicture}
\caption{Idealized transition from sticking through partial slip to gross slip during increasing tangential loading. A forecast may precede the measured partial-slip cue; a reactive correction uses the observed cue. Dark regions and arrows illustrate sliding qualitatively, not an actual strain field. An effective controller can prevent gross slip, so the sequence is not inevitable.}
\label{fig:contactcontrol}
\end{figure}

A simple local controller adjusts normal force in response to a measured slip cue while respecting force limits and actuator dynamics. A predictive controller instead estimates the probability of loss of contact within future time $\Delta t$ under each candidate command. The relevant comparison must use the same sensory history available at decision time, account for the computational delay of prediction, and record gross slip, recovery, load and completion. A high frame-wise detection score is not sufficient if corrective motion arrives only after gross slip. Conversely, a controller that prevents slip by systematically overgripping can appear successful while damaging objects. Figure~\ref{fig:contactcontrol} illustrates the distinction between measured incipient motion and forecasts used by a controller.

\subsection{Dexterous manipulation and contact-mode transitions}
Manipulating an object within a multifinger hand is qualitatively different from holding its pose fixed with a parallel-jaw gripper. The relative position and orientation between fingers and object change; the hand may deliberately slide at one contact while maintaining sticking at others. Contact mode becomes a decision variable as well as a latent state. A feasible object wrench can be written schematically as $w=G(q,c)f$, where $f$ stacks the contact forces, $q$ describes hand configuration, $c$ describes the active contacts and $G$ is a grasp map in a specified object frame. Satisfying the required wrench is not sufficient: feasible contact forces must satisfy friction and actuator constraints, and motion must respect finger workspace and collision limits. A change of contact mode may change $G$ and the admissible force set discontinuously.

A tactile policy can exploit broad coverage rather than high spatial resolution at a single fingertip. In \cite{yin2023rotating}, a simulated reinforcement-learning policy is transferred to a physical multifinger hand using distributed binary touch and no external visual observation at deployment for object rotation. This is evidence that sensor placement, coverage and a task-appropriate representation can matter as much as tactile-image detail. It does not imply that binary touch alone is sufficient for precise force control, fragile handling, or arbitrary novel dexterous tasks. The hand configuration and training dynamics remain part of the solution.

A complementary visual--tactile learning approach \cite{ye2026dexterity} combines pretraining on human demonstrations with reinforcement and online imitation learning for a multifinger hand. The study reports an 85\% success rate across five challenging tasks and 25 objects and tests transfer to three tasks sharing similar coordination patterns. This is a direct manipulation result, but the specified evaluation objects and shared coordination patterns define its scope. The broader question is whether tactile generalization persists when object properties and expected contact sequences depart jointly from those seen during training. For finger gaiting, reorientation and handovers, regrasp counts and recovery behavior complement measurements of final pose error and dropped objects.

\subsection{Contact-rich assembly, insertion and constrained motion}
The final stages of assembly often require correcting pose errors on the scale of fit tolerance. Vision can locate a geometry sufficiently accurately to begin approach, while forces, local touch and proprioception refine the state after contact. Excess lateral load during insertion may indicate offset, angular misalignment, friction or an obstructed path. A controller needs to distinguish these causes or execute a safe exploratory correction; blindly descending along a visually predicted alignment can jam rigid parts. Compliance and impedance regulation help bound interaction forces, but they do not eliminate the need for an accurate contact model when tight tolerances or damage thresholds apply.

Force-conditioned diffusion policies have been investigated for transferring insertion skills across precision tasks \cite{wu2024tacdiffusion}. The method uses a wrench-space output and addresses the mismatch between the policy update rate and the faster controller. Its transfer endpoint is insertion success under the study's selected conditions rather than arbitrary assembly generalization. Policies integrating optical, acoustic and peripheral visual cues in a single contact-sensing design \cite{zhao2025polytouch} illustrate another route to contact-aware action learning. In addition to policy success, the mechanical durability of a sensor affects whether a result can translate into repeated manipulation in deployment. An experiment should therefore report both the mechanical lifetime protocol and the task distribution, avoiding the inference that durability alone establishes robust control.

In articulated manipulation, an accurate joint model can support planned motion, whereas local contact stabilization can provide a useful alternative when the global kinematic structure is uncertain. The prior-free tactile-informed approach in \cite{zhao2024tacman} tests manipulation of articulated objects by maintaining reliable contact during the interaction. This complements geometric articulation inference \cite{murali2025artreg,sturm2011probabilistic} rather than superseding it: an estimated joint axis is useful for planning across longer horizons, while contact feedback addresses residual geometric uncertainty and disturbances. When the mechanism changes or is imperfectly modeled, task success and abnormal constraint forces both matter.

\subsection{Deformable and fragile objects}
When shape varies during contact, a rigid pose alone does not describe the state required for manipulation. A force that securely holds one object can crush a second of identical geometry; a package with moving contents can generate changing external moments even though its total mass is unchanged. Measurement of local indentation provides evidence concerning a coupled hand--object stiffness, not necessarily an intrinsic material modulus. Residual deformation, pressure at critical regions (where measurable) and recovery after unloading provide useful measures in deformable-object transport. A force limit is only a proxy for damage unless calibrated against a relevant physical criterion.

Force-aware demonstration learning explicitly considers the action space rather than treating force measurements solely as a feature supplied to a position policy. In \cite{helmut2025farm}, demonstrations and a compatible deployed gripper support learning commands that include pose, grip width and force. The study compares tasks requiring different force profiles, including dynamic adaptation. This motivates evaluation under matched contact geometry and independent force references. For the closed-container example, one test should vary wall compliance at fixed mass, and another should vary the fill at fixed wall construction. Otherwise a model could infer a convenient mass--compliance correlation rather than extract evidence from the intended probing action. The prehensile experiments in \cite{duttaCMLF2026} and the earlier tactile manipulation study \cite{kaboli2016tactile} illustrate distinct targets: estimation of latent properties and adaptation of executed grasping behavior.

\subsection{Reactive, predictive and interactive manipulation}
The distinction between reactive, predictive and interactive manipulation lies in how evidence affects the next decision. A reactive controller uses recent measurements to regulate the current interaction. A predictive controller forecasts consequences under alternative commands, with a stated horizon. An interactive controller purposefully chooses a physical action to acquire information for subsequent decisions. One system may use all three: a local slip reflex, a planner forecasting future load during a lift, and an exploratory press when compliance is uncertain. Treating them as mutually exclusive algorithms would obscure the role of feedback at different time scales. The central comparisons are therefore between matched sensing and control configurations, not between labels attached to architectures.

A controlled ablation could begin with a reactive tactile baseline, add predictive state evolution without changing the sensing or permissible actions, and subsequently allow exploratory contact selection within the same interaction budget. Vision-only and proprioceptive baselines are useful where appropriate. Comparisons intended to assess individual learning components require equivalent sensor inputs. Distinguishing sensing errors, incorrect contact transitions, constraint violations and planning failures helps identify the limiting component.

\section{Comparative evidence and evaluation}\label{sec:evaluation}
\subsection{What the representative experiments establish}
Table~\ref{tab:study-evidence} compares the intervention and endpoint rather than ranking different numerical metrics. It distinguishes changing the next measurement from changing the estimator, and both from changing the manipulation policy.

\begin{table}[htbp]\centering\small
\caption{Representative primary studies. Study-specific endpoints are shown in their original units.}
\label{tab:study-evidence}
\begin{tabularx}{\textwidth}{@{}>{\raggedright\arraybackslash}p{.18\textwidth}*{3}{>{\raggedright\arraybackslash}X}@{}}
\toprule
Study & Action and observation & Comparison and outcome & Boundary of evidence\\
\midrule
Active shape estimation \cite{duttashape}
& Robot acquires visual and tactile surface points; the action selector chooses another view or touch.
& Modality-specific information gain drives iterative superquadric fitting; the endpoint is recovery of object shape from sequential observations.
& The representation restricts the geometry. A fitted surface is not independent verification of unobserved topology or of grasp success.\\
Sequential registration \cite{murali2021active}
& A robot adds sparse contacts to measurements from a visual point cloud.
& Tactile information is selected to refine alignment to a reference model; the endpoint is pose estimation, not complete shape coverage.
& Depends on the reference shape and point associations; no evidence here of contact-force prediction.\\
Rigid-object filtering \cite{dutta2025predictive}
& Arm and gripper perform planar non-prehensile pushes and prehensile pulls; the estimator uses visual and tactile observations.
& For homogeneous pushes, graph variants with active vs.\ uniform action selection: normalized error 0.17 vs.\ 0.29 for friction; 0.11 vs.\ 0.07 for mass (Table~I).
& Neither error measures transferable 3-D inertia identification. Keep property-wise results, even when the average improves.\\
Cross-modal latent filtering \cite{duttaCMLF2026}
& Two-arm setup, with visual and tactile measurements along prehensile interactions; physical properties varied in the object set.
& With vs.\ without cross-modal links: nominal stiffness errors 7.9 vs.\ 9.8 in the source's $\times100$ scale. Dropout intervention is applied to preprocessed observations (Table~1).
& Preprint. Property regression and input-corruption robustness do not isolate an advantage of predictive control on hardware.\\
\bottomrule
\end{tabularx}
\end{table}

\subsection{Evidence from executed manipulation}
\label{sec:physicaloutcomes}
Table~\ref{tab:physicaloutcomes} addresses outcomes of executed actions, separately from reconstruction and classifier scores. Even within this subset, experimental protocols differ in sensing, objects, task variation and definitions of success. Absolute success rates cannot be directly ranked across the studies.

\begin{table}[htbp]\centering\small
\caption{Selected manipulation experiments. Reported outcomes retain their study-specific scope. Preprint-version results should be distinguished from archival results.}
\label{tab:physicaloutcomes}
\begin{tabularx}{\textwidth}{@{}p{.18\textwidth}XXX@{}}\toprule
Study & Action and sensing & Reported physical outcome & Limits of evidence \\\midrule
Touch-based rotation \cite{yin2023rotating} & Multifinger rotation; distributed binary touch
& Sim-trained policy deployed on real hand, including unseen objects
& Rotation task and hand-specific observation/action space \\
Multitask dexterity \cite{ye2026dexterity} & Monocular images and binary contact; pretrained and online-trained policy
& 85\% success across five tasks and 25 objects; tests on three related unseen tasks
& Transfer to tasks with similar coordination; not arbitrary unseen tasks \\
Precision insertion \cite{wu2024tacdiffusion} & Wrench-space diffusion policy with rate-matching filter
& 95.7\% zero-shot transfer success as reported for selected novel precision tasks
& Preprint version; task suite and tolerances determine interpretation \\
\bottomrule
\end{tabularx}
\end{table}

For the multitask dexterity and insertion studies, the tasks and action spaces differ materially from one another. A new common evaluation would need to define which object variations, tolerances, contact disturbances and actuation limits are shared before comparing success rates.

An informative prediction-policy experiment should also compare forecasts generated but not used in control with forecasts used to replan. This isolates the decision-making contribution from improved representation or additional model capacity. Pair trials by object and initial condition where feasible; include failures to initiate an action, aborts, and unsuccessful recovery in the reported denominator. In a safety-constrained setting, abstaining may be desirable, but the abstention rate and the completion rate must remain visible as separate metrics.

\paragraph{Container example: evaluating the grasp decision.} A controlled experiment could compare vision-only grasp selection, tactile feedback and predictive control at fixed contact surfaces, initial poses, force limits and object sets. Varying wall compliance and fill distribution independently would help isolate the contributions of each estimate. The evaluation would record not only the number of probes but the resulting decisions: lifting, revising the contacts or aborting. Retention, damage, completion time and correction latency provide complementary outcome measures. This is an evaluation design, not an outcome from the cited papers \cite{bohg2017interactive,kaboli2016tactile,dutta2025predictive}.

\subsection{Property-centered evaluation}
\begin{table}[htbp]\centering\small\caption{Proposed evaluation matrix for object-centered multimodal inference. Entries describe test requirements, not measured rankings.}
\begin{tabularx}{\textwidth}{>{\raggedright\arraybackslash}p{.20\textwidth}*{3}{>{\raggedright\arraybackslash}X}}\toprule
Object class & Ambiguity & Discriminating evidence & Downstream test \\\midrule
Opaque rigid & Pose symmetry, hidden shape & Multiple nonparallel contacts and views & Alignment and insertion \\
Transparent & Invalid depth and apparent background & Free-space constraints and surface contact & Collision-free grasp \\
Articulated & Joint type, axis and motion limits & Relative link motion during controlled pulls & Opening and repositioning \\
Deformable & Unloaded shape versus deformation & Force and deformation over several loads & Damage-limited transport \\
Heterogeneous & Mass distribution and friction & Lifting, tilting and controlled sliding & Stable reorientation \\
\bottomrule\end{tabularx}\end{table}
Choose the outcome according to the consequence of estimation error. For a transparent object, test whether the estimated occupied volume prevents collision. For an articulated object, measure constraint forces when the estimated joint axis is used to execute a motion. For a deformable package, record damage as well as placement error. Comparisons should use the same object splits, actuation limits and reference instrumentation.

\subsection{Method selection}
\begin{table}[htbp]
\caption{Qualitative comparison of representative methodological families. These are structural trade-offs rather than empirically measured rankings.}
\small\begin{tabularx}{\textwidth}{p{0.23\textwidth}XX}
\toprule Family & Principal strength & Main limitation\\\midrule
Geometric alignment & Explicit pose and metric correspondence & Sparse overlap, symmetry and calibration errors\\
Probabilistic shape primitives & Compact geometry and tractable uncertainty & Limited expressivity for cavities and topology\\
Implicit surface models & Flexible local surface reconstruction & Computational cost or dependence on learned priors\\
Discriminative multimodal learning & Efficient recognition and task prediction & Dataset dependence and limited uncertainty interpretation\\
Cross-modal transfer & Exploitation of complementary training signals & May transfer spurious correlations or suppress unique information\\
Differentiable filtering & Sequential physical inference with learned dynamics & Dependence on excitation, model validity and uncertainty calibration\\
Structured latent filtering & Predictive inference for properties that are difficult to model & Latent identifiability and intervention generalization\\\bottomrule
\end{tabularx}
\end{table}
The choice of state representation depends on the measurement and the task. For rigid-object registration, a pose in $SE(3)$ and a surface model permit explicit contact residuals. For deformable objects, a rigid pose cannot account for changes in local geometry under load; a deformation field or a latent dynamical state is needed. The price of a latent representation is that its coordinates need not correspond to identifiable physical parameters. Evaluating these alternatives on the same task requires reporting both prediction accuracy and the physical quantities recoverable from the state.

A comparison of explicit and learned models requires equivalent observation and action budgets. An analytical baseline indicates whether a learned residual captures previously unmodeled contact dynamics. Conversely, an unconstrained learned model helps isolate the contribution of the structural prior. The effect of individual components is most readily established by controlled ablations.

\subsection{Evaluation, datasets and reproducibility}
Existing resources support complementary aspects of benchmarking rather than a single end-to-end standard. Touch and Go provides naturally collected paired observations for association and future prediction \cite{yang2022touchgo}; TacBench tests optical tactile representations across specified downstream tasks \cite{higuera2024sparsh}; multi-sensor paired datasets support evaluation of static and dynamic transfer \cite{feng2025anytouch}; and multisensory datasets additionally include non-image touch signals \cite{higuera2025tacx}. In each case, distinguish the dataset's acquisition modality, labeling protocol and unit of independence. A frame-level downstream split may share contact histories or object identities across training and test sets. For world-model and action-policy evaluation, independent robot interaction sequences with recorded commands and physical outcomes are necessary. A dataset valuable for pretraining need not be adequate for evaluating counterfactual action selection.

Existing studies often use different object sets, tactile sensors, action budgets and performance metrics. Direct comparisons across papers are therefore problematic unless the evaluation conditions are matched. A reconstruction method tested on rigid convex objects should not be ranked against a method for deformable objects using unrelated errors. An estimator of physical properties evaluated after a long, carefully designed interaction should not be compared solely by accuracy with an estimator permitted a single brief contact.

\begin{table}[htbp]
\caption{Proposed benchmark dimensions for predictive visuo-tactile robotics.}
\small\begin{tabularx}{\textwidth}{p{0.23\textwidth}XX}
\toprule Capability & Suggested metrics & Essential experimental conditions\\\midrule
Recognition & Balanced accuracy, macro-F1, calibration & Separate objects or sensors across training and test sets\\
Reconstruction & Chamfer distance, surface F-score, coverage & Reference geometry, force level, observed versus completed regions\\
Pose and tracking & Translation and symmetry-aware rotation error, failure rate & Occlusion, contact transitions, motion and initial uncertainty\\
Physical inference & Parameter error, interval coverage, predictive likelihood & Independent physical measurements and varied excitation\\
Cross-modal prediction & Conditional likelihood, calibration, missing-modality robustness & Novel property combinations and contradictory evidence\\
Active exploration & Error versus action count, time and contact cost & Matched budgets and passive or random baselines\\
Manipulation & Task success, slip, damage, completion time & Novel objects, controller latency and matched sensing\\\bottomrule
\end{tabularx}
\end{table}

Evaluation should distinguish interpolation within known object categories from generalization to novel objects, sensors and actions. Object-level splits prevent leakage through repeated views or contacts. Sensor transfer tests require documented calibration and mechanical differences, rather than merely changing camera viewpoint. Simulation can provide large-scale geometry and physical labels, but real contact signals depend on friction, elastic response, wear and electronics that may not be represented accurately. Simulated evidence should be validated against real measurements before claiming real-world transfer.

Report the prediction horizon and the event from which it is measured. For a scalar forecast, assess a calibrated distribution with a proper score and report interval coverage by test condition. If the estimate triggers another touch, also report how often it does so and whether the added measurement changes the action. An offline prediction score cannot capture this cost by itself.

A reproducible report should document sensor models and placement, coordinate transformations, synchronization, sampling rate, action trajectories and force limits, object composition, data splits, baseline implementations and computation time. Repeated trials and uncertainty intervals should be reported at the object level where possible. Ablations should isolate cross-modal priors, active action selection, learned noise and physical constraints rather than remove several components simultaneously.

\subsection{Evaluation of geometry and physical predictions}
Pose metrics should explicitly specify the direction and frame of each transform. For estimated and reference rotations $\hat R,R\in SO(3)$, the geodesic angular error is
\begin{equation}
e_R=\arccos\!\left(\operatorname{clip}\left(\frac{\operatorname{tr}(R^\top\hat R)-1}{2},-1,1\right)\right).
\end{equation}
Translation error is $e_t=\|\hat t-t\|_2$ in a common coordinate frame. For symmetric objects, minimize the rotation or surface discrepancy over the admissible symmetry transformations instead of penalizing equivalent poses. When scale is estimated, report scale separately rather than conflating it with translation. A symmetric squared Chamfer discrepancy between nonempty point sets $P,Q$ is
\begin{equation}
d_{\rm CD}(P,Q)=\frac{1}{|P|}\sum_{p\in P}\min_{q\in Q}\|p-q\|^2+\frac{1}{|Q|}\sum_{q\in Q}\min_{p\in P}\|p-q\|^2.
\end{equation}
It has units of squared length and depends on sampling density; it does not measure topology, signed free-space violations or the accuracy of prospective contact normals. Report measured and completed regions separately, with coverage at a specified distance tolerance and independent ground truth. For transparent objects, distinguish erroneous depth from genuinely unobserved space. For articulated objects, specify joint-axis direction up to the appropriate sign ambiguity and assess position error relative to the axis line rather than an arbitrary point on it.

For physical predictions, an evaluation should use independent mass, force and displacement measurements and hold out object instances and combinations of material and geometry. If $F_{\rm pred}$ is a predictive cumulative distribution for a scalar physical quantity, a nominal central interval of level $1-\alpha$ can be formed from its $\alpha/2$ and $1-\alpha/2$ quantiles. Report empirical coverage and interval width together; broad intervals can attain coverage without being useful. These are recommended evaluation definitions, not reported comparative results. For grasping, report paired or randomized comparisons with matched interaction budgets, confidence intervals at the independent trial or object level, and physical damage or recovery outcomes alongside task success.

\section{Open challenges and research directions}
\subsection{Physically grounded and transferable representations}
A transfer experiment should specify which contact variable the source and target both observe. Cross-embodiment transfer adds a further requirement: commands and contact forces must be interpreted in the target robot's geometry, contact affordances, and actuation limits. An invariant representation of material response is a distinct goal from an invariant torque command. A shared physical state with device-specific likelihoods is one candidate model. It cannot replace calibration or recover a signal unavailable to the target device. Evaluate a remounted sensor separately from a new transduction principle.

\subsection{Counterfactual prediction and causal validation}
An action-conditioned model trained on recorded interactions may interpolate within those actions without predicting the effects of a new intervention. Experiments with held-out loading, approach and motion conditions, and independent variation of mass, geometry and stiffness, can distinguish interpolation from prediction under intervention. Observations collected after the intervention provide the relevant reference.

\subsection{Foundation and world models as supporting technologies}
Pretrained optical tactile encoders have been evaluated on force regression, slip classification and other laboratory tasks \cite{higuera2024sparsh}. These results concern representation learning. A world model for manipulation requires a further test: whether forecasting under a candidate command changes the command and improves the physical outcome relative to a matched feedback policy. An accurate generated contact image alone does not test that claim. Future benchmarks should compare pretrained and task-specific estimators under controlled changes of physical properties, quantify multi-step prediction calibration, and measure how forecast errors propagate into force-control and action-selection failures. Comparisons of frozen, adapted and jointly trained representations require matched data and computational resources. Demonstrations used for encoder training must remain separate from policy evaluation trials.

\subsection{Task-directed exploration and adaptive embodiment}
Adjustable compliance or excitation changes the observation model. A comparison should record those settings and ask whether adaptation reduces probe time or load at a fixed estimation error. For distributed tactile surfaces on robotic hands or bodies, low-latency event processing and local controllers may help reduce communication and computation, while global visual--tactile inference operates at a slower time scale. Event detection latency, energy consumption, calibration and closed-loop recovery are more informative comparisons than raw throughput alone. Related work on large-area textile gesture recognition \cite{fumelli2024gesture} illustrates the impact of variation in hand size, motion and pressure on temporal tactile signal processing; analog resistive-memory training and inference for gesture recognition \cite{clerico2025reram} explores a complementary route toward resource-constrained processing. The latter is hardware-aware simulation of edge learning and inference, not verification of a deployed dexterous force controller. These results motivate measuring energy and latency with representative contact workloads before applying such computing principles to manipulation. 

\subsection{Safe uncertainty-aware manipulation}
An extra touch can improve a state estimate or damage a fragile object. An evaluation of uncertainty-aware policies should record the choice to proceed, probe again or abort, distinguishing object damage from successful task completion. Prediction and live feedback can then be compared at fixed force limits, observation budgets and initial configurations.

\section{Conclusions}\label{sec:close}
The main advantage of integrating vision and touch is that they constrain different aspects of the physical state. Visual observations provide the geometric context for an interaction, while tactile measurements reveal local contact conditions and changes that may not be visible. The usefulness of touch depends on the action that generates the measurement: an indentation, a sliding motion or an unsupported lift excites different physical properties. In the reviewed approaches, active perception and interactive learning can consequently be understood in terms of the information acquired through particular actions, whether for estimating the state of an individual object or for learning a model transferable to other objects.

Grasping and manipulation also require accounting for the mechanical consequences of uncertainty. A secure grasp may require additional force, but that same force can permanently deform an object. During dexterous reorientation or insertion, changes in the contact configuration alter both the tactile measurements and the set of feasible actions. This makes reliable local feedback particularly important, even when a longer-horizon planner has access to a good estimate of object geometry or dynamics.

Pretrained tactile representations and visuo-tactile world models offer promising means of transferring knowledge and anticipating contact transitions. Their practical value, however, depends on whether they preserve the relevant physical variables and predict outcomes under previously unseen actions. Future work should establish those capabilities using independently measured loads, contact events and object motion, and determine whether the predictions improve closed-loop grasp retention, manipulation accuracy, damage avoidance and recovery. The challenge is to develop models that are transferable without losing the underlying physical information needed to control contact.

\section*{Acknowledgments}
The OpenAI was used to assist with editing, and literature searches.

\bibliographystyle{spmpsci-sequential} 
\bibliography{references}
\end{document}